# Within-Day Movement of Wildfire Ignition Risk: A Forecast-Driven Detection and Intensity Framework

*Miguel Esparza*[1*], *Ali Mostafavi*[1]

[1] *Urban Reslience.AI Lab, Zachry Department of Civil and Environmental Engineering, Texas A&M University, College Station, TX 77840, United States of America*

*Corresponding Author: mte1224@tamu.edu

## Abstract

Wildfire ignitions are not spread evenly across the day, yet the forecasts used to prepare for them are issued as a single daily map. This creates a temporal mismatch as response resources are staged hour by hour, while ignition risk is reported as one value per day. Furthermore, ignition forecasts are typically read in isolation from the intensity a fire would reach once it starts. This research addresses these gaps by establishing a forecast-driven sub-daily framework that resolves ignition risk into four 6-hour windows and pairs it with a static ignition intensity surface. The framework integrates two predictive components. The detection component is an XGBoost model that uses day-ahead High-Resolution Rapid Refresh (HRRR) weather forecasts with terrain, fuel, human access and calendar features to rank cells by the likelihood of a first satellite fire detection in each window. The intensity component estimates the fire radiative power a cell would produce if ignited. A bivariate local spatial association analysis then links the two surfaces. The framework was applied to Texas using GOES first detections from 2022 to 2026. The results demonstrate that the sub-daily model catches more fires than a daily model at every flagged budget on the full Texas population, and that its risk surface moves within the day, with over half of the hexagons changing cluster class in at least one window. Mechanism analysis shows that landscape and human access carry the model's skill, while an hour-of-day prior carries its movement, and that the fires it misses most fall overnight and on forecast-lightning days. By separating where fires start from how hard they would burn and when, the framework supports decision-makers in pre-positioning crews, timing patrols and identifying where the forecast should be trusted or supplemented.

## 1. Introduction

Wildfire preparedness is a problem of timing as much as of location. Suppression crews, aerial reconnaissance, and prevention patrols are staged across sub-daily operational shifts, yet data-driven wildfire ignition forecasts are almost universally issued as a single daily map whose meteorological inputs reflect an assumed mid-afternoon peak (Rodell et al., 2024). Ensuring that data-driven methods capture the granularity of ignition risk is paramount as fire-conducive weather is intensifying (Calkin et al., 2023), wildland-urban interface (WUI) expansion continues to place human infrastructure into flammable landscape(Abatzoglou & Williams, 2016; Radeloff et al., 2018), and fuel loads have accumulated under decades of fire exclusion (Mahmoud & Chulahwat, 2020). Moreover, most wildfire ignitions are caused by human activity and occur on private lands (Short, 2022). This makes ignitions more destructive and intense (Hantson et al., 2022; Singh et al., 2025). Therefore, prevention efforts such as home ignition mitigations (i.e. clearing defensible space) can help mitigate this issue (Miller & Ager, 2013). In Texas, satellites recorded 57,100 first fire detection spots between August 2022 and July 2026. In fact, between January and July 2026, 58% of first fire detections occurred within a single six-hour afternoon window, whereas only 2% occurred overnight. This highlights the importance of considering sub-daily windows for ignition risk assessments. Whereas, collapsing 24 hours into a single cell-day score would obscure these insights. Even a time-resolved first-detection ranking answers only half of the pre-ignition readiness question. Effective anticipatory decision-making requires evaluating three dimensions prior to a reported start: (1) *where* an ignition is likely to emerge, (2) *when* within the operational day that emergence peaks, and (3) *how intensely* the surrounding landscape would burn if ignited. To capture these effects, the research combines outputs from machine learning models related to both ignition detection (at a sub-daily scale) and ignition intensity. In fact, Miller and Ager (2013) divided wildfire risk into the likelihood that a fire occurs, the intensity it reaches, and the effects of that intensity (Miller & Ager, 2013), which further emphasizes the need for a framework that considers ignition detection and intensity. Moreover, Xu et al. (2025) separate wildfire paradigms into: (1) ignition risk, the probability that a fire starts at a location and time; (2) burning risk, the probability that an existing fire reaches that location; (3) fire detection, which identifies fires already burning (Xu et al., 2025). These theoretical paradigms highlight the importance of capturing multiple aspects of wildfire risk into methodological frameworks. Omitting the detection and intensity paradigms can cause blind spots. For example, two locations sharing identical rankings for a satellite first detection can diverge fundamentally in fire behavior: one area may experience frequent, low-energy roadside or agricultural debris burns easily contained by routine patrol, whereas another may rarely record a detection yet harbor fuel continuity capable of releasing extreme radiative energy upon ignition. Reading occurrence likelihood in isolation from conditional fire severity can hinder insights and preparedness plans; therefore, a holistic framework is needed to ensure actionable insights.

From a practical standpoint, resolving ignition detection at a sub-daily scale, and coupled with ignition intensity, carries immediate significance for pre-ignition preparedness and early-attack logistics. Wildland fire agencies operate under strict personnel, apparatus, and aviation constraints across huge jurisdictional territories, making blanket continuous vigilance impossible. A day-ahead, window-resolved ignition forecast enables practioners to transition from reactive dispatch to proactive, shift-level resource pre-positioning. Examples could include staging engine strike teams, initial-attack hand crews, bulldozers, and aerial reconnaissance assets along specific high-risk corridors prior to the exact six-hour window when ignitions are expected to surge. Moreover, the probability of containing a newly started wildfire decays rapidly once fireline intensity exceeds initial-attack thresholds, and 60% of North American wildfires reaching peak intensity within 24 hours of detection (Luo et al., 2026). For these reasons, compressing discovery and travel times by even tens of minutes can determine whether an ignition remains a routine size-up or escalates into an uncontained conflagration(Andela et al., 2022). By dynamically narrowing the daily search space to the specific hours and districts where human activity and flammable fuels coincide, sub-daily occurrence rankings allow managers to align crew readiness and patrol routing directly with the diurnal rhythm of fire emergence. Pairing sub-daily likelihood with conditional intensity also informs monitoring. Elevated windows indicate where cameras, analysts and satellite alerts should focus, and landscapes with low likelihood but high potential intensity mark remote places where few people would report a start.

Existing modeling paradigms address fragments of this triad without resolving their day-ahead sub-daily coupling. Classical physics-based simulation systems (FARSITE, FlamMap, FSPro, and FSim) project fire growth from known ignitions or aggregate thousands of synthetic weather realizations into multi-decadal burn probability and flame-length exceedance surfaces (Mark A Finney, 2006; Mark A Finney et al., 2011; Mark Arnold Finney, 1998). However, these simulation hazard layers do not indicate where or in which shift tomorrow's ignition detections will emerge. However, machine learning classifiers have demonstrated meaningful daily ignition detection predictions, at various spatial scales, from weather, topography, fuel moisture, and human-access predictors (McNorton et al., 2024; Pourmohamad et al., 2026; Tong & Gernay, 2023a). Additionally, hourly numerical weather prediction indices now track sub-daily fluctuations in active fire radiative output (Ardid et al., 2025; James et al., 2025; Rodell et al., 2024). However, it remains untested whether resolving first detections into sub-daily operational windows reveals a spatial reorganization of ignition hotspots across the day. Moreover, previous studies highlight that assessing a single component of ignition risk can achieve misleadingly high sample metrics that could conceal what physical or anthropogenic signals drive ignition risk rankings, thus creating blindspots. (Pourmohamad et al., 2026; Xu et al., 2025).

To address these gaps, this study establishes and evaluates a two-axis, sub-daily ignition risk framework. For ignition detection, the research uses continuous Geostationary Operational Environmental Satellite (GOES) active fire detections as they have the temporal resolution necessary for the sub-daily component of the framework. For example, the Advanced Baseline Imager (ABI) scans every five minutes (Li et al., 2022; Schmidt et al., 2020) so each first detected fire can be placed in its six hour window. While reported ignition records like the FPA-FOD database are available, they do not have the necessary temporal resolution, nor recent data, to perform a sub-daily analysis; therefore, this research ignition label is approximated by the first GOES detection of a fire. For ignition intensity, the research uses polar-orbiting Visible Infrared Imaging Radiometer Suite (VIIRS) radiative retrievals. This modeling approach is similar to Kumler-Bonfanti et al. (2026), as they use the fire radiative power (FRP) from satellite images to measure ignition intensity (Kumler-Bonfanti et al., 2026). The GOES detections cover 2022 to 2026, and the VIIRS record used for intensity ranges from 2014 to 2026. The first axis is a dynamic sub-daily ignition detection model (XGBoost) that ranks every H3L8 hexagon (0.74 $km^2$) across four six-hour windows. This model uses various features for prediction such as static terrain, fuel, county drought, human-access infrastructure, calendar, hour-of-day encodings, and High-Resolution Rapid Refresh (HRRR) weather forecasts. The second axis is a time-invariant conditional ignition intensity model trained on static landscape and infrastructure-proximity attributes to estimate peak daytime VIIRS FRP on newly detected fire cell-days. Because the conditional intensity surface is held fixed by design, any within-day transition in a region's combined risk regime is strictly attributable to sub-daily movement along the detection axis. Once the modeling is assessed, the research maps both axes at a single-state scale (H3L5, ~253 $km^2$) through univariate and Bivariate Local Indicators of Spatial Association (LISA and BI-LISA). To assess the underlying reasons why the patterns occur from both the machine learning (ML) modeling and spatial analysis, the research examined SHAP attributions, retrained feature-group ablations, and statistically examined the BI-LISA clusters.

The overarching objective of this study is to determine what resolving wildfire ignition risk into sub-daily windows adds to a daily forecast when coupled with conditional radiative intensity, and what physical and anthropogenic mechanisms govern that added information. Specifically, we investigate three linked research questions:

1. **RQ1 (Sub-Daily Diurnal Resolution vs. Daily Aggregation):** *To what extent does resolving day-ahead ignition detections into four six-hour windows obtain more fire related insights than an identical daily model and a historical climatology, and how does the risk map change across the day?*

   To address this question, the research assesses an XGBoost model at two temporal resolutions, daily and sub-daily, trained under two configurations. The first, a tri-state configuration with Texas, New Mexico and Oklahoma. The second configuration is with Texas only. The models are first compared on a matched sample, then the single state model is scored on every hexagon in Texas. Training under both configurations checks that the results do not depend on training with one state. On the full population, performance is measured at fixed budgets. A budget is the share of cell-windows an operator would flag. For example the top 10%, and recall is the share of real first detections that fall inside the flagged set. Assessing every model at the same budget compares them at the same effort. Budgets are set both statewide and within each window, which separates how well a model ranks places from how it spreads its effort across the day. The sub-daily model is compared with the daily model and with a climatology that ranks places by how many first detections they recorded in each window in past years. Finally, the LISA maps of the single-state configuration show whether, and where, the risk map changes across the four windows.

2. **RQ2 (Bivariate Coupling of Dynamic Detection and Conditional Intensity):** *What does pairing window-level ignition detection with a static intensity surface reveal, and how do the high-detection, low-intensity (High–Low) and low-detection, high-intensity (Low–High )class behave across the day?*

   This question is addressed by first assessing the ignition intensity model’s performance (Spearman correlation, $R^2$ and high-tercile recall) on the tri-state and single state configurations. This will provide a baseline understanding of static intensity of the observed study area. Then, the BI-LISA analysis is preformed, where the variables are both the detection model and intensity model’s outputs. The map will highlight the behavior of different cluster types across the six-hour windows.

**RQ3 (Mechanisms of Within-Window Spatial Ranking and Model Blind Spots):** *To what extent do within-window spatial rankings rely on non-substitutable day-ahead forecast weather versus static landscape structure, human-access geography, and learned diurnal priors—and what mechanisms explain why spatial occurrence models systematically under-score remote High-Low and Low–High landscapes?*

To accomplish this, the different clustering categories of the BI-LISA analysis will be examined through a Kruskal-Wallis test. Then SHAP and feature importance assessments will be done on the ignition detection model to understand what drives its behavior. Finally, each feature group is removed and the model is retrained, to measure what the model loses without it.

# 2. Literature Review

Forecasting wildfire risk must not be composed of a single quantity. Following Miller and Ager (2013), it is the composition of the likelihood that a fire occurs, the intensity it would reach, and the effects that intensity produces (Miller & Ager, 2013). Most predictive work addresses one component at a time and at a daily or coarser resolution. This literature review is composed of studies in each ignition paradigm and statistical analysis associated with wildfire mapping. Section 2.1 provides an overview of ignition detection, which asks where and when a fire will be found. Section 2.2 discusses ignition intensity formulations, which asks how severe a fire would be if one started. Finally, section 2.3 highlights statistical and ML methods for wildfire preparedness.

## 2.1 Ignition detection

Classical approaches for wildfire modeling, such as FARSITE, FSPro and FlamMap simulate growth from a known start (Mark A Finney, 2006; Mark Arnold Finney, 1998). Moreover, these methods could be computationally expensive for large study areas (Esparza et al., n.d.; Esparza,

Battala, et al., 2026). Therefore, there has been a shift to data-driven efforts, particularly using satellite imagery. For example, convolutional networks have been used to map next-day wildfire spread, achieving F1 scores of 0.342, as seen in Huot et al. (2022)’s benchmark study. Next-day wildfire maps can be enhanced by considering physical components of wildfire spread (Huot et al., 2022). Han et al. (2026) proposed a dual-branch network that models fuel and weather as separate streams, reaches a state-of-the-art F1 of 0.417 (Han et al., 2026) on the Huot et al. (2022) benchmark dataset. Additionally, Esparza et al. (2026) considered how directional biases and similar historic fires could add interpretability to these maps (Esparza, Ayanzadeh, et al., 2026). With these considerations operational managers can use physical features from the fire for decision making, and the model F1 score reached up to 0.4292 (Esparza, Ayanzadeh, et al., 2026). Zhao et al. (2025) developed a dataset for multi-temporal predictions. By integrating different sources of satellite data, they have valuable spatial information that can help contextualize the predictions and have spread maps for up to six days (Zhao et al., 2024). These studies enhance wildfire preparedness in near-real time as they use satellite images to assess how the fire will propagate over at the daily level. However, a dominate feature in this domain is the previous-day’s fire mask (Esparza, Ayanzadeh, et al., 2026; Han et al., 2026). These spread models require a fire to exist and are effective as an event is on-going. However, they cannot say where a fire will start. This effort requires models that can predict the temporal and spatial patterns of ignition.

Ignition modeling is a different paradigm than modeling fire propagation. Xu et al. (2025) highlights separate ignition risk, the probability that a fire starts at a location and time, from burning risk, the probability that an existing fire reaches a location (Xu et al., 2025). Most machine learning studies blur the two by labelling cells from burned area or hotspot products, so their outputs combine ignition with propagation (Xu et al., 2025). The drivers of ignition are well established from those records. Weather governs fuel flammability, human activity supplies most of the ignition sources, and terrain and vegetation shape where fires start (Balch et al., 2017; Syphard et al., 2008). Human-caused fires account for more than 60% of ignitions in the western United States and are concentrated near roads, infrastructure and intermediate population densities (Pourmohamad et al., 2025; Syphard et al., 2008), while lightning ignitions concentrate at higher elevation and on steeper terrain, away from settlement (Narayanaraj & Wimberly, 2012). Pourmohamad et al. (2025) show these regimes are separable from attributes alone, classifying natural ignitions against human ignitions with 93% accuracy with a gradient-boosted tree model (Pourmohamad et al., 2025). Zhang et al. (2025) reach a similar conclusion for Texas (Zhang et al., 2025). Their decision tree modeling efforts focused on lighting-ignited fires and found 60% of those fires reside in shrubland and grassland.

Machine learning has made ignition predictive at daily resolution. Vilar et al. (2010) fit a daily 1 km logistic model for human-caused ignition in Madrid with an AUC of 0.70 (Vilar et al., 2010). Tong and Gernay (2023) trained an ensemble of random forests on 76 predictors over 24,867 $km^2$ of northern California at 3 km resolution, reaching a recall of 0.67 and a specificity of 0.87, with topographic wetness, population density and developed land cover the most important predictors (Tong & Gernay, 2023a). Pourmohamad et al. (2026) scaled this to more than 500,000 ignition records across the western United States and exposed a limitation in spatial ignition modeling (Pourmohamad et al., 2026). When the researchers trained against random regional-seasonal absences, their results yielded near-perfect test scores by trivially separating summer fire weather from winter conditions while flagging most of the western United States on dry days. This shows that stratifying absences by date and location restored realistic spatial discrimination at lower headline scores and showed that weather alone cannot pinpoint ignitions (Pourmohamad et al., 2026). At the global scale, McNorton et al. (2024) have made a daily, 9 km probability-of-fire forecast operational at ECMWF (McNorton et al., 2024). These models operate at a daily resolution by using same-day observed weather, or forecasts aggregated to a daily temporal scale. Therefore, the model output is not available at the hourly level which could limit decision making. Similar models report performance at a single threshold on a sample whose positive share is set by the sampling design, which Xu et al. (2025) note inflates scores when the model is applied at the real base rate (Xu et al., 2025).

The limits of a daily assumption has been observed in the ignition detection domain. Fire danger is still most often assessed from daytime conditions (Balch et al., 2022). Rodell et al. (2024) show that a daily fire weather index represents potential fire severity at an assumed mid-afternoon peak (Rodell et al., 2024). Their hourly index, driven by numerical weather prediction and validated against 917 stations, captures extreme conditions at night and in the early morning that the daily value cannot represent (Rodell et al., 2024). James et al. (2025) built the first hourly fire-weather index for a convection-allowing model, the High Resolution Rapid Refresh (HRRR). They found it reproduces the diurnal cycle of fire activity better than a climatological cycle for most hours of the day (James et al., 2025). Luo et al. (2026) give the physical reason these matter (Luo et al., 2026). Moreover, Potential burning hours across North America rose 36% between 1975 and 2024, 60% of fires now reach peak intensity within 24 hours of detection, and 14% of active fire days peak at night (Luo et al., 2026). Feature engineering has moved in the same direction: seasonal cross-features that encode when in the year a predictor matters improved every one of six classifiers in Su et al. (2024), and Ardid et al. (2025) showed that 30-minute station weather, fed to a random forest, anticipated 11 of 15 fires with 47% better discrimination than a daily danger index (A et al., 2024; Su et al., 2024). As seen, sub-daily weather has shown value for wildfire prediction efforts. There is limited use of this temporal scale for ignition detection. This study addresses the question with a sub-daily detection model that scores every cell of Texas in four six-hour windows from the previous day's HRRR forecast and compares it with a daily model built on the same label, features and training design.

## 2.2 Ignition intensity

Ignition intensity is the second component of wildfire risk in this study. Historically, intensity has been modeled from physical simulations. Fireline intensity and flame length follow from fuel, moisture and wind (Rothermel, 1972). The satellite observable of intensity is fire radiative power, the rate of radiant energy release, which is proportional to the rate of fuel consumption (Wooster et al., 2005). Landscape hazard products aggregate simulated intensity into long-run expectations. FSim produces burn probability and flame-length exceedance at the landscape scale, and Wildfire Hazard Potential ranks land by expected fire behavior over decades (Scott & Reinhardt, 2001). These products describe exposure for fuel planning. They are not conditional on a new ignition at a given cell, and they were not built to be read against a detection score.

The second direction is data-driven and recent. Thapa et al. (2024) forecast daily fire radiative energy for western US fires with a random forest, explaining 48% of variance one day ahead against 2% for persistence, and found that near-surface weather and the latest observed FRP carry most of the skill (Thapa et al., 2024). Kumler-Bonfanti et al. (2026) predict next-hour FRP from the day-before FRP, hour of day and weather, and keep geostationary and polar-orbiting retrievals in separate models because their sensors differ (Kumler-Bonfanti et al., 2026). James et al. (2025) fit their hourly index directly to FRP. All three predict the intensity of a fire that is already burning, from its own recent radiative power (James et al., 2025). None predicts the intensity a fire would reach if a cell ignited, from the land alone. The closest precedent for a static, forecast-free surface is operational rather than intensity-specific: O'Connor et al. (2017) predicted potential fire-control locations across 34,000 $km^2$ of Idaho and Nevada from topography, fuels and roads, with no weather input, at 69% accuracy on independent fires, and argued that under all but extreme conditions, topography and fuels govern fire behavior (O’Connor et al., 2017).

Detection and intensity have been modelled apart. Ignition models treat occurrence without regard for fire size (Pourmohamad et al., 2026). Intensity models require an active fire. Human-ignited fires are, on average, more intense than natural ones because they start nearer to values at risk (Andela et al., 2022)  which means the two components are correlated through cause but not identical. No study has paired a window-level detection score with a static intensity surface at the resolution at which detections occur, so the cells where likelihood and potential severity disagree have never been located, and whether that disagreement changes within a day is unknown. To bridge this gap, the study trains a time-invariant intensity model on fuel, canopy and terrain to predict the peak radiative power a cell would reach if a fire started there and pairs it with the sub-daily detection score. Because the intensity surface is fixed by design, any within-day change in a cell's combined status is attributable to detection alone.

## 2.3 Spatial analysis

Ignition patterns are spatially clustered events. Fire-prone land is contiguous along fuel, terrain and human-access gradients (B. Chen & Jin, 2022). Zhang et al. (2025) report lightning ignitions in Texas clustering in the needleleaf forests of the east. While this study was purely a machine learning framework, it shows how causes of ignitions drive cluster patterns within Texas (Zhang et al., 2025). Coogan et al. (2022) concluded a similar finding in British Columbia, as ignitions caused by humans sat near population centers, roads, and valleys (Coogan et al., 2022).

Conversely, lightning derived ignitions were fewer and occurred in remote terrain. These locational patterns can be quantified through spatial analysis(Anselin, 1995). In the wildfire domain, Akyurek (2023) applied the Getis-Ord and local Moran’s I test on two decades of European fires (Akyürek, 2023). They found northern Portugal to be the most persistent hotspots for ignitions. Wildfire risk has also been assessed with the BI-LISA statistic, where a second variable is placed beside fire activity. Poudyal et al. (2012), used this method to find hot spots where wildland fire risk and social vulnerability are both high (Poudyal et al., 2012). Chas-Amil et al. (2022) found the high wildfire risk and high social vulnerability areas of Galicia to be remote and sparsely populated (Chas-amil et al., 2022). Chakraborty and Soroka (2026) used the bivariate statistic across 82,739 US census tracts to locate where wildfire risk and social vulnerability coincide (Chakraborty & Soroka, 2026). They found a quarter of the high-high tracts reside in California and Texas. Lim and Chae (2026) paired resident population with wildfire frequency across South Korea and found a spatial mismatch (Lim & Chae, 2026). This study found high-high clusters are near the metropolitan areas. Low-high clusters are in mountain provinces where visitor and agricultural ignitions dominate, leading them to recommend prevention strategies differentiated by quadrant rather than uniform across the country. This study demonstrates how spatial analysis can be used for policy recommendations and diverge from uniform mitigation methods. To build off the existing spatial analysis groundwork, this research aims to assess areas with both ignition detections and intensity areas, as well as examine the clusters. No study has used the bivariate statistic to pair ignition likelihood with intensity, or to ask whether that pairing changes within a day.

## 3. Data and Study area

The framework integrates two complementary satellite and environmental data streams corresponding to a detection and intensity axes of pre-ignition risk. This section describes the data behind the framework’s two axes. Section 3.1 covers the GOES label and the features associated with the detection model, which change with each six-hour window. Section 3.2 covers the VIIRS intensity label and its static predictors. To check that the results do not depend on training with one state, both the sub-daily and daily detection models are first trained under two geographical configurations using the matched sampling strategy that is described in Section 4.1: (1) a Tri-state configuration pooling Texas, New Mexico, and Oklahoma, and (2) a Texas-only configuration. Both configurations are evaluated on identical held-out Texas test data. Full-population evaluation and spatial cluster diagnostics then consolidate on Texas for three reasons: (1) Texas contains the largest fire sample (57,100 GOES first-detection episodes between August 2022 and July 2026, compared with 6,653 in New Mexico and 45,071 in Oklahoma); (2) scoring the complete unscored hexagon-window population of a single large state keeps forward evaluation computationally tractable without negative-sampling bias; and (3) contiguity-based LISA and BI-LISA permutation tests require a single contiguous regional domain.

## 3.1 Ignition Detection Data

To isolate the contribution of temporal resolution, two detection configurations are constructed: (1) a sub-daily model scoring every cell across four non-overlapping six-hour windows per day, and (2) a daily model scoring every cell once per operational day. Both models share the exact same episode-start source data, static landscape and human-access layers, drought and calendar terms, hyperparameter recipe, and date splits. They differ solely in whether HRRR forecast weather enters as a six-hour window peak versus a 24-hour daily peak and in the inclusion of cyclic hour-of-day terms in the sub-daily model. The label is first detection of a fire by the ABI on the GOES-East and GOES-West satellites, obtained from NASA FIRMS. GOES was chosen over polar-orbiting sensors because it scans continuously and resolves the time of first detection to the scan, which is what a sub-daily label requires. Detections with confidence of 10 or below are discarded. Detections in the same cell are grouped into episodes, and a new episode begins after three or more days without a detection, so that a long-burning fire counts once. Each episode's first detection is assigned to an H3L8 hexagon (0.74 $km^2$) and to one of four non-overlapping six-hour UTC windows: 00Z (18:00–24:00 CST), 06Z (00:00–06:00), 12Z (06:00–12:00) and 18Z (12:00–18:00). A cell-window is positive if an episode begins in it. For the daily model, a cell-day is positive if an episode begins in any of its four windows. Cells with persistent heat sources (gas flares and industrial sites) are excluded from the universe. Cells still burning from an earlier episode are not removed, so they count as non-fire cell-windows.

Some first detections are not new ignitions. A first detection is defined per cell, so a fire that is already burning and spreads, or drifts across a GOES pixel, into a neighboring cell starts a new episode there. As mentioned, the GOES first detections act as a temporal proxy of ignitions in this study, a necessary limitation of the sub-daily component of this analysis. Of the 11,785 test fires, 15.8% had another GOES detection within about 3 km in the 24 hours before their window began. These carry-over fires are most common in the evening (27%), afternoon (20%) and overnight (19%), and rare in the morning (7%). The model is trained on the label as defined. Removing carry-over fires from the test set lowers recall by about two points and changes no comparison in the test period.

Meteorological predictors are extracted from NOAA's operational HRRR 12Z (06:00 CST) forecast cycle issued on the morning preceding the target operational day (lead times 24–45 hours; table 1), guaranteeing that all four window rankings are available day-ahead for shift planning. Within each six-hour window, the research takes the most fire-conducive value across the two three-hourly forecast lead times falling inside that window—maximum 2-m air temperature, maximum vapor pressure deficit (VPD), maximum 10-m wind gust, and minimum soil moisture availability—while the daily baseline takes the corresponding peak across the operational day. County-level drought status is assigned from the most recent weekly U.S. Drought Monitor release published prior to the 12Z HRRR forecast issue, and calendar features are computed on the local Central Standard Time (CST) operational date.

**Table 1: Sub-Daily Window Definitions and Day-Ahead HRRR 12Z Run Forecast Lead Hours**

| Operational Window (UTC) | Fixed Local Time (CST, UTC−6) | HRRR 12Z (Prior-Day 06:00 CST) Forecast Lead Hours |
| --- | --- | --- |
| Morning (12Z) | 06:00 A.M. to 12:00 P.M. | f24, f27 |
| Afternoon (18Z) | 12:00 P.M. to 06:00 P.M. | f30, f33 |
| Evening (00Z) | 06:00 P.M. to 12:00 A.M. | f36, f39 |
| Overnight (06Z) | 12:00 A.M. to 06:00 A.M. | f42, f45 |

The features allocated in the detection model, as seen in Table 2, have been identified as common drivers for wildfire ignitions predictions(Abatzoglou & Kolden, 2011; Chuvieco & Congalton, 1989; Kondylatos et al., 2022; Malik et al., 2021; Tang et al., 2021). Short-term temperature, VPD, wind gusts, and soil moisture regulate fine-fuel desiccation complemented by cumulative county drought. Vegetative fuel structure and baseline fire behavior potential are encoded via FSim mean annual burn probability and 4-ft flame-length exceedance probability (flep4), alongside canopy bulk density and canopy base height (Scott & Reinhardt, 2001). Topography is captured by elevation, slope, aspect, and EPA Level III ecoregion. Distances to the nearest road and electric transmission powerline encode proximity to human ignition sources(Balch et al., 2017; Chuvieco & Congalton, 1989; Malik et al., 2021), while cyclic calendar, weekend/holiday, and hour-of-day terms represent seasonal and time-of-day patterns. Two interaction terms combine FSim burn probability with forecast VPD and with county drought. The rationale is because dryness raises ignition risk mainly where fuels can carry a fire (Pausas & Paula, 2012) and engineered feature crosses have improved fire-risk classifiers (Su et al., 2024). Both are constrained to increase risk monotonically, as seen in Section 5.3.

**Table 2: Ignition Detection Target Label and Predictor Specification**

| Category | Feature(s) | Definition | Source |
| --- | --- | --- | --- |
| **Label** | First detection (ignition proxy) | Start of a GOES ABI active-fire episode in the H3L8 cell (confidence > 10; new episode after ≥ 3 detection-free days), assigned to a 6-h window or operational day | GOES-East and GOES-West ABI (GOES-16, 17, 18 and 19) |

| Category | Feature(s) | Definition | Source |
| --- | --- | --- | --- |
| **Forecast weather from HRRR database (4)** | (1) Temperature<br>(2) Vapor pressure deficit<br>(3) Wind<br>(4) Soil moisture | (1) 2-m air temperature peak; (2) vapor pressure deficit peak; (3) 10-m wind gust peak; (4) minimum soil moisture availability (6-h window extreme vs. 24-h day extreme) | NOAA HRRR 12Z run (day-ahead) |
| **Drought (1)** | Drought score | Weekly county drought severity category from latest release prior to forecast issue | U.S. Drought Monitor |
| **Static: terrain (4)** | (1) Elevation (meters)<br>(2) Slope (degrees)<br>(3) Aspect (degrees)<br>(4) Ecoregion | (1) Cell mean elevation in meters; (2) slope angle in degrees; (3) aspect in degrees; (4) EPA Level III ecoregion categorical identifier | (1) USGS (2) 3DEP (3) DEM<br>(4) U.S. EPA |
| **Static: fuel (4)** | (1) Average burn probability<br>(2) Flep4<br>(3) Canopy bulk density<br>(4) Canopy bulk height | (1)Mean annual burn probability; (2) conditional probability of flame length > 4 ft; (3) canopy bulk density and (4) canopy base height | USFS FSim & LANDFIRE |
| **Static: human access (2)** | (1) Road distance<br>(2) Powerline distance | Euclidean distance (km) from H8 cell centroid to nearest (1) primary or secondary road and (2) electric transmission line | U.S. Census TIGER/Line & HIFLD |
| **Calendar (6)** | (1)Sine month, (2) Cosine month, | (1,2) Cyclic month and (3,4) day-of- | Derived |

| Category | Feature(s) | Definition | Source |
| --- | --- | --- | --- |
| | (3) Sine day of the week, (4) Cosine day of the week<br>(5) is weekend, (6) is holiday | week encodings, (5) weekend indicator, and (6) U.S. federal holiday flag. All are in Central Standard Time | |
| **Hour of day (2)** | (1) Sine hour,<br>(2) Cosine hour | Cyclic (1) sine and (2) cosine encoding of the 6-h window's UTC start hour | Derived |
| **Interactions (2)** | (1) Average burn probability x Vapor pressure deficit<br>(2) Average burn probability x Drought | Multiplicative interactions: (1) Average Burn probability x Vapor pressure deficit (2) Average burn probability x Drought | |

All data are partitioned strictly chronologically so every test evaluation constitutes a true forward out-of-sample forecast (table 3). Training spans August $15^{th}$, 2022 through December $31^{st}$, 2024 across three random seeds. Calendar year 2025 serves as the validation set for hyperparameter selection and isotonic score calibration checks, after which model weights and feature recipes were frozen. Finally, the test set spans January 1 through July 31, 2026. A later forward season, August $1^{st}$ to October $31^{st}$, 2026 was scored after every model and threshold was frozen. It covers 84 of those 92 days, because 8 days within one day of a GOES no-data day were excluded, and it holds 3,610 first detections. The rationale behind this was to provide the model a season it never saw, and emulate a day-ahead forecasting tool, which supplements the proposed analysis that address the research questions.

**Table 3: Data Allocation**

| Split | Period | Use |
| --- | --- | --- |
| Training | 15 August 2022 – 31 December 2024 | Model fitting (three seeds) |

| Split | Period | Use |
| --- | --- | --- |
| Validation | 1 January – 31 December 2025 | Recipe selection (first half); blend weight (full year) |
| Test | 1 January – 31 July 2026 | All reported classification, spatial and mechanism results |

## 3.2 Ignition Intensity Data

The second paradigm in this study is ignition intensity, which refers to how severe a fire will be once it starts. The reason to model intensity in conjunction with detection is for prioritization efforts. Detection provides information on what areas a fire could ignite, while intensity helps rank the detected cells. It can also discover cells that have high intensity, yet low detection and vice versa. If these areas get overlook, and ignite that could exacerbate planning and recovery efforts.

Conditional intensity is quantified via daytime fire radiative power (FRP, in MW) retrieved by the 375 m active-fire product from polar-orbiting VIIRS sensors. VIIRS 375 m retrievals are used exclusively for the intensity target because they resolve sub-kilometer radiative energy bursts that ~2 km geostationary pixels spatially average out, whereas VIIRS's limited daily overpasses cannot timestamp six-hour episode onset. Across the archived state records, duplicate retrievals, low-confidence flags, zero-FRP detections, and persistent industrial/flaring heat sources are removed. To measure radiative intensity near episode initiation rather than multi-day perimeter conflagrations, only newly active fire cell-days are retained. This is defined as daytime detections in an H3L8 cell having zero detections in that cell or its six ring-1 neighbors during the preceding three days. For each eligible cell-day, the regression target is $\log(1 + \mathrm{FRP}_{\mathrm{peak}})$, where $\mathrm{FRP}_{\mathrm{peak}}$ is the maximum daytime-overpass FRP (MW) recorded in that cell on that day. Logarithmic transformation stabilizes the heavy right skew of Texas FRP observations (median peak: 5.4 MW; 99th percentile: 106 MW). Since the 375 m VIIRS detects smaller short-lived burns missed by GOES ABI and tracks perimeter expansion into unburned cells beyond a one-ring neighborhood after three days, the Texas VIIRS table comprises 167,281 eligible new-fire cell-days between January $1^{st}$ , 2014, and mid-September 2026.

The intensity model is trained only on static terrain, fuel and hazard structure, and distance to roads and power lines (table 4). These features describe the land and do not change on the time scale of weather, so an intensity score can be attached to each cell in advance, independent of any forecast. The intensity surface serves as a fixed backdrop against which the dynamic detection score can be read, so that any within-day change in a cell's combined status comes from detection alone. A weather-driven intensity score would move with the detection score and make the framework harder to interpret. Because the model uses only static features, it is not limited to the HRRR forecast period that constrains the detection model, and it is trained on eleven years of VIIRS new-fire cell-days in Texas, from January $1^{st}$ , 2014, to December $31^{st}$ , 2024, giving a steadier estimate of how the landscape shapes fire intensity. It is tested on the 25,778 cell-days from January 2025 to mid-September 2026. The test period is longer than the detection model's because a regression on fire intensity needs more fire cell-days for a stable estimate than the detection model needs fire windows.

**Table 4: Conditional Ignition Intensity Target Label and Static Predictor Specification**

| Category | Feature(s) | Definition | Source |
| --- | --- | --- | --- |
| **Label** | Fire Radiative Power (FRP) | log(1 + peak daytime-overpass FRP, MW) on newly active fire cell-days (no fire in cell or 6 neighbors in prior 3 days) | VIIRS 375 m Active Fire |
| **Terrain (4)** | (1) Elevation (meters)<br>(2) Slope (degrees)<br>(3) Aspect (degrees)<br>(4) Ecoregion | (1) Cell mean elevation in meters; (2) slope angle in degrees; (3) aspect in degrees; (4) EPA Level III ecoregion categorical identifier | USGS 3DEP / DEM<br><br>U.S. EPA |
| **Fuel & simulated hazard (5)** | (1) Average burn probability<br>(2) Flep4<br>(3) Canopy bulk density<br>(4) Canopy bulk height<br>(5) Canopy fuel load | (1)Mean annual burn probability; (2) conditional probability of flame length > 4 ft; (3) canopy bulk density and (4) canopy base height; (5) canopy fuel load | USFS FSim & LANDFIRE |
| **Static: human access (2)** | (1) Road distance<br>(2) Powerline distance | Euclidean distance (km) from H8 cell centroid to nearest (1) primary or secondary road and (2) electric transmission line | U.S. Census TIGER/Line & HIFLD |

# 4. Methodology

Figure 1 summarizes the three-stage methodological pipeline: (1) training and benchmarking the sub-daily (6 -hour) and daily XGBoost first ignition detection ranking models under a contemporaneous negative sampling method (using AUC-PR and AUC-ROC for the first benchmark step) and then evaluate the recall metric on the full unscored Texas hexagon population (Section 4.1 to Section 4.3); (2) estimating a static conditional VIIRS log-FRP intensity surface across all Texas H3L8 cells and coupling regional H3L5 detection and neighboring intensity surfaces via BI-LISA across diurnal windows (Section 4.4); then (3) diagnosing cluster drivers and feature substitutability via Kruskal–Wallis / Cliff's $\delta$ tests, SHAP attributions, and retrained feature-group ablations.

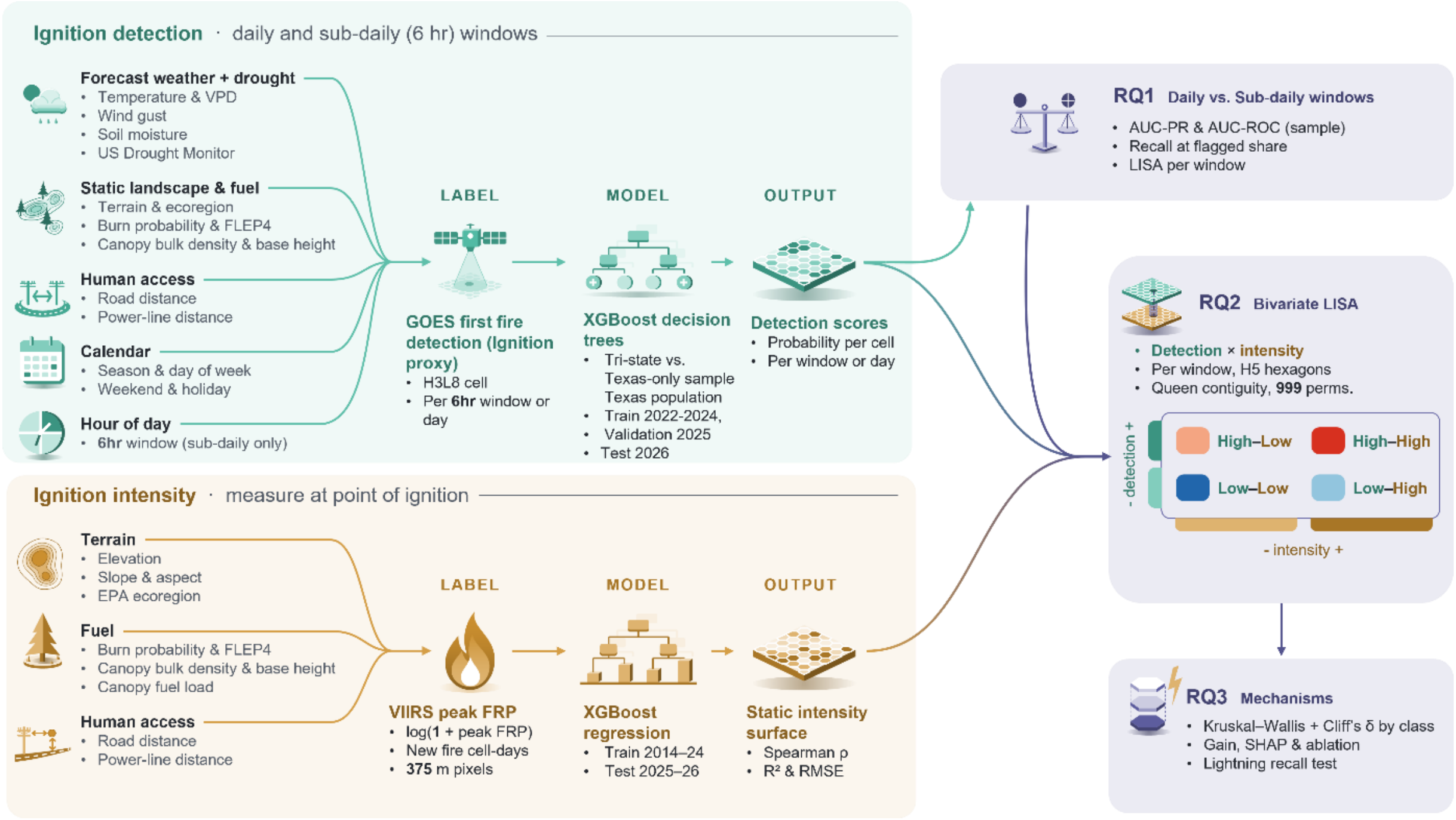

**Figure 1:** Methodological framework coupling (1) day-ahead sub-daily (6-hour) and daily GOES active-fire first-detection XGBoost ranking models with (2) a static VIIRS 375 m peak daytime log-FRP conditional intensity model via regional H5 Bivariate LISA (BI-LISA), followed by (3) non-parametric cluster effect-size, SHAP attribution, and feature-group ablation diagnostics.

## 4.1 Sampling method

For the ignition detection model, every cell-window in the label is either a first detection or not. For example, 0.0017% of Texas cell-windows over the 2026 test period are first detections. Training directly on many unstratified cell-windows is computationally intractable. Drawing non-fire examples at random across all dates and seasons is also a poor alternative. This is because a model trained that way assigns high probability almost everywhere on high fire-danger days and says little about where fires start (Pourmohamad et al., 2026). The research therefore builds a matched sample for training and for comparing the two training configurations. For every first detection, ten non-fire H3L8 cells are drawn at random from eligible cells in the same state, calendar date and six-hour window. The same matching is used for the validation and sample-level test comparisons (tables 5 and 6). This follows the temporally stratified sampling of Pourmohamad et al. (2026), with the match made on windows as well as the date (Pourmohamad et al., 2026). Each fire is compared only with places under the same large-scale weather, so the model learns which places ignite under the same conditions, not whether one day is more dangerous than another. This suits the operational question a decision maker faces: given tomorrow's forecast, where in the state to look? The trade-off is that the model may rely mostly on landscape and calendar features rather than forecast weather, since the day-to-day weather signal is removed by design. Section 5.3 tests this directly.

The matched sample is fair for comparing models with each other, because every model faces the same share of fires. Its absolute precision and F1, however, reflect the sample's design, in which 9.09% of rows are fires, rather than real conditions in Texas, where 0.0017% of cell-windows are. The population evaluation therefore uses recall at fixed budgets, which does not depend on how common fires are. Once the Texas-only models are frozen, the population evaluation (table 7) and the spatial analyses (figures 2 and 3) score every eligible cell in Texas, for every six-hour window and operational day from January $1^{st}$ to July $31^{st}$, 2026. Evaluating on the full population removes any bias from how negatives were sampled, makes each flagging budget a real share of Texas cell-windows, and keeps all 11,785 out-of-sample first detections. The intensity model is evaluated differently because it is a continuous regression on fires only. It is trained on the 141,503 Texas new-fire cell-days from 2014 through 2024 and tested on the 25,778 cell-days from January 2025 to mid-September 2026. Applying it to every Texas cell gives a statewide intensity surface that extends the static landscape relationships it learned to cells that have not burned.

## 4.2 Classification Metrics

On the 1:10 matched test sample (tables 5 and 6), configurations are compared using threshold-free AUC-ROC (the probability that a randomly selected fire cell outranks a non-fire cell from the same date and window) and AUC-PR (the area under the precision–recall curve, which emphasizes the top-ranked places). Ninety-five percent confidence intervals for the difference in AUC-PR between configurations come from 300 bootstrap resamples of calendar days, which accounts for fires on the same day not being independent.

On the full Texas population (table 7), the share of fires falls from 9.09% in the matched sample to 0.0017%, a factor of about 5,000, which changes any metric that depends on precision. Let $s$ denote the model's ranking score, $y \in \{0, 1\}$ the first-detection label, $\pi = P(y = 1)$ the base rate of fires, and $\hat{y} = 1[s \geq \tau]$ the flag at threshold $\tau$. Recall $R(\tau)$ and the odds of precision satisfy Equations (1) and (2):

$$R(\tau) = P(s \geq \tau \mid y = 1) \quad (1)$$

$$P(\tau) / (1 - P(\tau)) = [\pi / (1 - \pi)] \cdot [R(\tau) / FPR(\tau)] \quad (2)$$

Recall depends only on the fires ($y = 1$), so it does not change when the base rate falls, whereas the odds of precision scale with $\pi / (1 - \pi)$. The model's scores are also rankings rather than calibrated probabilities. Population performance is therefore measured as recall at fixed budgets.

A cell-window is flagged when its score is among the highest the model assigns, and the budget is the share of cell-windows flagged. For example, a 10% budget flags the top-scoring 10% of all Texas cell-windows in the test period, which is the share of land and time an operator would watch. Recall at that budget is the share of real first detections that fall inside the flagged set. Each model's threshold $\tau$ is set at the quantile of its own scores that gives the budget, so every model is compared at the same effort. Budgets of 1%, 5%, 10% and 20% are reported (R@1% to R@20%). Budgets are set in two ways. A statewide budget uses one threshold across all windows, so each ranking decides how much of its effort to spend in each window. A within-window budget sets the threshold separately in each window, which compares only how well each ranking orders places within that window. AUC-PR is also reported as lift over the base rate (AUC-PR / $\pi$), which measures how much more concentrated fires are in the model's ranking than at random.

For the intensity regression on $\log(1 + \text{peak FRP})$ (Table 10), performance on the 25,778 held-out Texas new-fire cell-days is measured with the Spearman rank correlation ($\rho$), which tests whether more intense fires are ranked higher; the coefficient of determination ($R^2$) and root-mean-square error (RMSE) on the log scale; and high-tercile recall, the share of the most intense third of fires that the model places in its own top third. A random ranking gives $\rho = 0$ and a high-tercile recall of 0.333.

Two baselines put the detection results in context. The daily model is identical to the sub-daily model except that weather enters as a daily peak and there is no hour-of-day term, so any difference between them comes from the temporal resolution. The climatology baseline uses no weather and no model. It ranks each H3L5 hexagon by how many first detections it recorded in each window during the training years, 2022 to 2024, and scores every cell in that hexagon the same way. Ties are broken at random by a fixed per-cell value. A forecast model is only useful if it matches or beats what the historical record already says (Phelps & Woolford, 2021). The climatology is also combined with the model by averaging each cell-window's model and climatology percentiles, with the weight chosen on the 2025 validation year, to test whether the two carry different information.

## 4.3 Machine Learning

The ignition detection model is a gradient-boosted decision tree trained with XGBoost (T. Chen & Guestrin, 2016). The detection model is a classifier, and the intensity model is a regression on $\log(1 + \text{peak FRP})$. Tree ensembles were selected due to their strong performance on tabular data as well as their ability to process a mix of categorical and continuous features (Esparza, Battala, et al., 2026).

A decision tree partitions the feature space with a sequence of binary splits. Each split is chosen to make the resulting group as pure as possible in the label. The tree will grow until a maximum depth or minimum number of samples per leaf is reached. A single tree is simple to compute and interpret; however, it is subjected to overfitting because it can keep splitting until it memorizes the training rows. This is mitigated by the gradient boosting algorithm as it fits many shallow trees in sequence. Each new tree is fit to the gradient of the loss with respect to the current predictions. This way, it corrects the residual errors of the previously built trees. The contribution of this correction is scaled by the learning rate. XGBoost implements this with a second order approximation of the loss. For each candidate split it evaluates the gain from the gradient and curvature statistics of the rows in the node, with a regularization term that penalizes the number of leaves and size of the leaf weight.

To maintain architectural parity, both detection models share an identical regularized hyperparameter configuration selected on the first half of 2025: maximum tree depth of 10, 2,000 boosting rounds, learning rate $\eta = 0.02$, minimum child instance weight of 30, and row and column subsampling ratios of 0.8 per tree. In the detection classifier, positive instances within the 1:10 matched training table are additionally weighted by the negative-to-positive ratio via XGBoost's scale position weight parameter without synthetic oversampling. The intensity model uses a separate fixed recipe chosen in advance and not tuned: 700 trees, depth 6, learning rate 0.03, minimum child weight 30 and an L2 penalty of 2. A validation set is only needed to choose settings or decision thresholds, and this model has neither, so no year is held out for it. Every model is trained with three random seeds, and its scores are averaged across seeds to produce the final ranking.

## 4.4 Spatial analysis

The classification metrics summarize how well each model ranks cells, but they do not provide information on where the risk is. Additionally, there is no context regarding if the ignition prone cells cluster together nor if a place that ignites are places that would burn severely. Therefore, this research examines spatial analysis to provide empirical patterns on ignition risk. The spatial aggregation for the ML models was H3L8; however, it is too fine for a statewide map and produces clusters that would reflect individual pixels rather than regions. Therefore, the research aggregates the study area for the spatial analysis into H3L5 cells. The mean of the cells within the H3L5 are obtained to assign the scores. Regional counts use two groups of EPA Level III ecoregions, assigned by the most common ecoregion among a hexagon’s cells. East and Central Texas is ecoregions 29 to 35, which include the Edwards Plateau and the Southern Texas Plains. West Texas and the plains are ecoregions 23 to 27.

Spatial dependence across the H3L5 grid is encoded via a binary six-neighbor hexagonal ring-1 edge-contiguity spatial weight matrix $\mathbf{W}$ ($w_{ij} = 1$ if hexagons $i$ and $j$ share one of six hexagonal edges, and 0 otherwise; row-standardized for spatial lag computation). First, the global Moran's I tests for statewide spatial autocorrelation against a null of spatial randomness ($I \approx 0$), at $p < 0.05$ (Moran, 1948). Significant global surfaces are decomposed into local spatial regimes via univariate LISA (Anselin, 1995), which would address the remainder of RQ1. Next, the global bivariate Moran's I is computed between detection and intensity, and the BI-LISA statistic decomposes it into local clusters. By pairing focal-hexagon detection score $z_i^{det}$ against the standardized spatial lag of neighboring conditional intensity $\sum_j w_{ij} z_j^{int}$ the research can address RQ2. Both the LISA and BI-LISA analysis are assessed for statistical significance via 999 conditional random permutations per hexagon ($p < 0.05$). No correction for multiple tests is applied across the 2,560 hexagons. In the bivariate case, significance depends only on the intensity of a hexagon's neighbors, so the same 1,255 hexagons are classified in every window (550 surrounded by high intensity and 705 by low). A hexagon's class then depends on whether its own detection score is above or below the statewide mean for the window. The bivariate map is therefore a cross-classification, and association between the two surfaces is tested with the global bivariate Moran's I. Classified hexagons fall into four local quadrants relative to statewide window means:

- **High–High (HH):** Focal hexagons with above-mean detection scores surrounded by above-mean neighboring detection (LISA) or above-mean neighboring conditional intensity (BI-LISA)—coincident high start likelihood and severe surrounding burning potential.

- **Low–Low (LL):** Focal hexagons with below-mean detection scores surrounded by below-mean neighboring detection or intensity—persistent cold spots on both risk axes.

- **High–Low (HL):** Focal hexagons with above-mean detection scores surrounded by below-mean neighboring detection (local spatial outlier in LISA) or below-mean neighboring conditional intensity (BI-LISA: areas experiencing frequent detections within milder-intensity surrounding landscapes).

- **Low–High (LH):** Focal hexagons with below-mean detection scores surrounded by above-mean neighboring detection (LISA) or above-mean neighboring conditional intensity (BI-LISA: "sleeper" zones where predicted start likelihood sits below the state mean yet adjacent landscapes exhibit high radiative intensity if ignited).

To evaluate how faithfully the sub-daily versus broadcast-daily bivariate maps reproduce observed diurnal geography, each model's four-quadrant classification (HH, HL, LH, LL, sharing the identical conditional intensity lag axis) is scored window-by-window against the observed GOES × neighboring-intensity quadrant map using chance-corrected Cohen's $\kappa$ computed from empirical class frequencies, with 95% confidence intervals on $\Delta\kappa = \kappa_{\text{sub-daily}} - \kappa_{\text{daily}}$. Two intervals are reported. The first resamples hexagons independently. The second resamples blocks of neighboring hexagons, because nearby hexagons are not independent.

# 5. Results

Section 5.1 evaluates RQ1 by comparing sub-daily and daily detection models across tri-state and Texas-only training samples (section 5.1.1), full-population Texas flagging budgets (section 5.1.1), and univariate LISA diurnal cluster maps (section 5.1.2). Section 5.2 addresses RQ2 by evaluating the conditional intensity model and examining diurnal regime transitions and sleeper zones via BI-LISA and Cohen's $\kappa$. Section 5.3 addresses RQ3 by dissecting BI-LISA cluster characteristics via Kruskal–Wallis and Cliff's $\delta$ statistics alongside SHAP attributions and feature-group ablations.

## 5.1 Ignition Detection Results

To determine if a sub-daily model has any noticeable classification differences with a daily model, two training paradigms are first compared (Table 5). A tri-state configuration (Texas, New Mexico, Oklahoma) and Texas-only configuration are tested on the matched sample of Texas rows (9.09% of fires). AUC-PR and AUC-ROC are reported for this test because they do not depend on a choice of threshold. This makes them a fair comparison across the four configurations. Both are evaluated on the same held-out Texas test data, which ranges from January to July 2026. The rationale for comparing the two configuration is to determine whether the sub-daily patterns hold when the training population changes. As seen, the sub-daily and daily patterns generally hold when more states are added.

**Table 5: Matched-sample ignition detection comparison**

| Training | Model | AUC-PR | AUC-ROC |
| --- | --- | --- | --- |
| Tri-state | Sub-daily | 0.289 | 0.742 |
| Tri-state | Daily | 0.281 | 0.738 |
| Texas-only | Sub-daily | 0.298 | 0.751 |
| Texas-only | Daily | 0.285 | 0.742 |

When comparing the two configurations, the differences in table 5 are rather small in absolute terms. The sub-daily model has a modest gain in both configurations in terms of AUC-PR (Tri-state: 0.289 for sub-daily vs 0.281 for daily; Texas: 0.298 for sub daily vs 0.285 for daily) and AUC-ROC (Tri-state: 0.742 sub-daily vs 0.738 for daily; Texas: 0.751 for sub-daily vs 0.742 for daily). Table 6 tests whether these differences are reliable or could arise from noise. Each comparison was tested with a date-block bootstrap, which resamples by calendar day because fires on the same day are correlated rather than independent draws. Every interval in table 6 excludes zero across 300 resamples.

**Table 6: Date-block bootstrap of pairwise configuration differences**

| Comparison | Δ AUC-PR | 95% interval |
| --- | --- | --- |
| Tri-state − Texas-only, sub-daily | −0.0082 | [−0.0154, −0.0024] |
| Tri-state − Texas-only, daily | −0.0049 | [−0.0079, −0.0016] |
| Texas-only: sub-daily − daily | +0.0129 | [+0.0041, +0.0216] |
| Tri-state: sub-daily − daily | +0.0096 | [+0.0041, +0.0160] |

Pooling New Mexico and Oklahoma typically lowers Texas AUC-PR, by 0.008 for the sub-daily model and 0.005 for the daily model. The effect is small but consistent, adding multiple states adds generalizability at a small expense of classification accuracy. Additionally, the sub-daily model reliably outranks the daily baseline under both training populations. These effects are modest in size, but they show that the gain is consistent rather than driven by noise. Table 5 and table 6 show that the sub-daily model ranks fires slightly better than a daily analysis in terms of classification metrics. However, the main difference between the two temporal aggregation lies in operational value. To visually explore this, the Texas-only models are carried forward to the population assessment and when conducting the spatial analysis. Reducing the analysis to a single state keeps a population assessment computationally feasible and visually interpretable. Moreover, it ensures the spatial weight matrix can focus on the state of interest, rather than overpopulating the matrix with zeros from neighboring states. Additionally, table 5 and table 6 demonstrated that the single and tri-state configuration are rather similar in terms of classification metrics, which further justifies the single state assessment for the remaining analysis.

Table 7 evaluates the Texas-only sub-daily and daily models on the full Texas population from January 1 to July 31, 2026, at the true base rate. AUC-PR is reported as lift over each row's own base rate, since the raw value is otherwise unreadably small. The sub-daily model is scored on 11,785 fire cell-windows and the daily model on 11,774 fire cell-days. The 11-fire difference comes from aligning UTC windows to local operational days at the edges of the test period. As described in Section 4.2, recall is the metric of focus for this population assessment, reported at fixed budgets so that each model is compared at the same effort. A historical climatology is added as a baseline. It ranks each H3L5 hexagon by how many first detections it recorded in that window during the 2022–2024 training years, with no weather and no model.

**Table 7: Sub-daily, daily and climatology on the full Texas population**

| Model | Unit | Fires | Base rate | AUC-ROC | AUC-PR lift | R@1% | R@5% | R@10% | R@20% |
| --- | --- | --- | --- | --- | --- | --- | --- | --- | --- |
| Sub-daily | 00Z | 761 | 0.0004% | 0.670 | 5.0× | 0.051 | 0.138 | 0.221 | 0.391 |
| Sub-daily | 06Z | 236 | 0.0001% | 0.720 | 20.0× | 0.172 | 0.289 | 0.334 | 0.484 |
| Sub-daily | 12Z | 3,958 | 0.0023% | 0.749 | 6.5× | 0.120 | 0.264 | 0.384 | 0.536 |
| Sub-daily | 18Z | 6,830 | 0.0040% | 0.787 | 14.0× | 0.199 | 0.390 | 0.489 | 0.621 |
| Sub-daily | Pooled cell-windows | 11,785 | 0.0017% | 0.785 | 12.4× | 0.181 | 0.355 | 0.463 | 0.609 |
| Daily | Cell-days | 11,774 | 0.0068% | 0.750 | 9.6× | 0.159 | 0.312 | 0.412 | 0.553 |
| Climatology | Pooled cell-windows | 11,785 | 0.0017% | 0.783 | n/a | 0.145 | 0.345 | 0.463 | 0.640 |

The afternoon window is the strongest on every metric and the evening window the weakest. The afternoon carries 58% of first detections and the evening 6%, so the afternoon part of the model is fit on roughly nine times as many fires. That difference in sample size is likely part of the gradient, rather than evidence that afternoon ignitions are inherently easier to rank. It is not the whole story, since the overnight window, with only 236 fires, ranks better than the evening and has the largest lift in the table. Those overnight values rest on few fires and should be read with that in mind.

Pooled across windows, the sub-daily model catches more fires than the daily model at every budget, and every difference is reliably above zero (at a 10% budget, +0.051 with a 95% interval of [+0.039, +0.065]). Against climatology the pooled picture is mixed. The model is ahead at a 1% budget, tied at 5% and 10%, and behind at 20%. The pooled comparison, however, mixes two things: a different score, and a different way of spreading the budget across the day. Table 8 separates them by setting the budget within each window. For the daily model, each day's score is assigned to all four of that day's windows, so both models are scored on the same cell-windows.

**Table 8: Recall at a 10% budget set within each window**

| Window | Fires | Sub-daily | Daily | Sub-daily − daily, 95% interval | Climatology | Sub-daily − climatology, 95% interval |
| --- | --- | --- | --- | --- | --- | --- |
| Evening (00Z) | 755 | 0.217 | 0.213 | [−0.027, +0.034] | 0.198 | [−0.042, +0.082] |
| Overnight (06Z) | 231 | 0.342 | 0.260 | [+0.029, +0.155] | 0.356 | [−0.104, +0.047] |
| Morning (12Z) | 3,958 | 0.383 | 0.379 | [−0.019, +0.028] | 0.283 | [+0.060, +0.141] |
| Afternoon (18Z) | 6,830 | 0.489 | 0.459 | [+0.013, +0.047] | 0.421 | [+0.023, +0.116] |

In the test period, against the daily model, the sub-daily model is reliably better overnight and, in the afternoon, and the two cannot be told apart in the evening and the morning. The gain from resolving the day is therefore concentrated in two windows rather than spread evenly across the day. Against climatology, the model is reliably better in the morning and the afternoon, ahead in the evening at tighter budgets, and tied overnight. The pooled tie with climatology therefore comes from how each ranking spreads its budget across the day, not from which one ranks places better. With one statewide threshold, climatology spends most of its budget in the afternoon, when most past fires happened, and almost none at night. Within the morning and afternoon windows, the forecast ranks places better than the historical record, while the record is better at saying which part of the day to spend effort in. The two can be combined after the fact by averaging each cell-window's model percentile with its climatology percentile, using a weight chosen in 2025. This blend catches 52% of fires at a 10% budget, against 46% for either one alone, which suggests the two carry different information. Fire history was left out of the model by design: the model learns from land, access, weather and time of day, so it can score places that have no record of fire.

The same models were also scored on a later season they had never seen, August to October 2026, after every model and threshold was frozen (table 9). This forward season is later in the year and has fewer fires than the test period. Similar to the previous tables, the sub-daily model beats the daily model at every budget, with every interval above zero. Climatology is equal or better overall in this season and reliably better at the 1% budget. The blend again gives the best ranking, catching 43.9% of fires at a 10% budget against 41.3% for climatology and 37.7% for the model. With the budget set within each window, the windows that carry the gain differ from the test period. The model reliably leads both baselines in the evening at every budget (at 10%, 0.508 against 0.292 for the daily model and 0.128 for climatology). In the afternoon it reliably leads climatology at a 10% budget (0.337 against 0.264) and the daily model at a 20% budget. The morning shows no reliable difference. Overnight, on 115 fires, nothing can be told apart, and the daily model is nominally ahead (0.444 against 0.313 at 10%), so the overnight gain of the test period does not repeat. The pooled gain over the daily model therefore persists, while the window that carries it varies with the season.

**Table 9: Forward season, August–October 2026, Texas population**

| Ranking | R@1% | R@5% | R@10% | R@20% |
| --- | --- | --- | --- | --- |
| Sub-daily | 0.089 | 0.254 | 0.377 | 0.540 |
| Daily | 0.073 | 0.209 | 0.323 | 0.481 |
| Climatology | 0.119 | 0.245 | 0.413 | 0.579 |
| Sub-daily − daily, 95% interval | [+0.002, +0.030] | [+0.024, +0.065] | [+0.031, +0.074] | [+0.038, +0.080] |
| Sub-daily − climatology, 95% interval | [−0.061, −0.002] | [−0.043, +0.058] | [−0.098, +0.024] | [−0.119, +0.029] |

This subsection addresses the first part of RQ1. The sub-daily model outranks the daily model under both training sets. On the full Texas population, the sub-daily model catches more fires than the daily model, with its gain concentrated overnight and in the afternoon in the test period, and in the evening in the forward season. Within each part of the day, it also ranks places better than the historical record in the morning and the afternoon of the test period, and combined with that record it gives the best ranking tested. Section 5.1.2 examines the spatial side of the question.

### Section 5.1.2: Spatial analysis

To complement the findings from section 5.1.1, the research performs spatial analysis on the model's population predictions using the LISA statistic, based on the January–July 2026 period means. This identifies statistically significant clusters of high or low detection scores (hot spots,

HH; cold spots, LL) and local outliers against their neighbors (HL, LH), at $p < 0.05$ over 999 permutations. Figure 2 shows this statistic computed separately for each of the four windows, for the sub-daily model, the daily model broadcast to every window, and the observed GOES first-detection rate. The main contribution of the sub-daily resolution is the map moving across the day, rather than a higher pooled score.

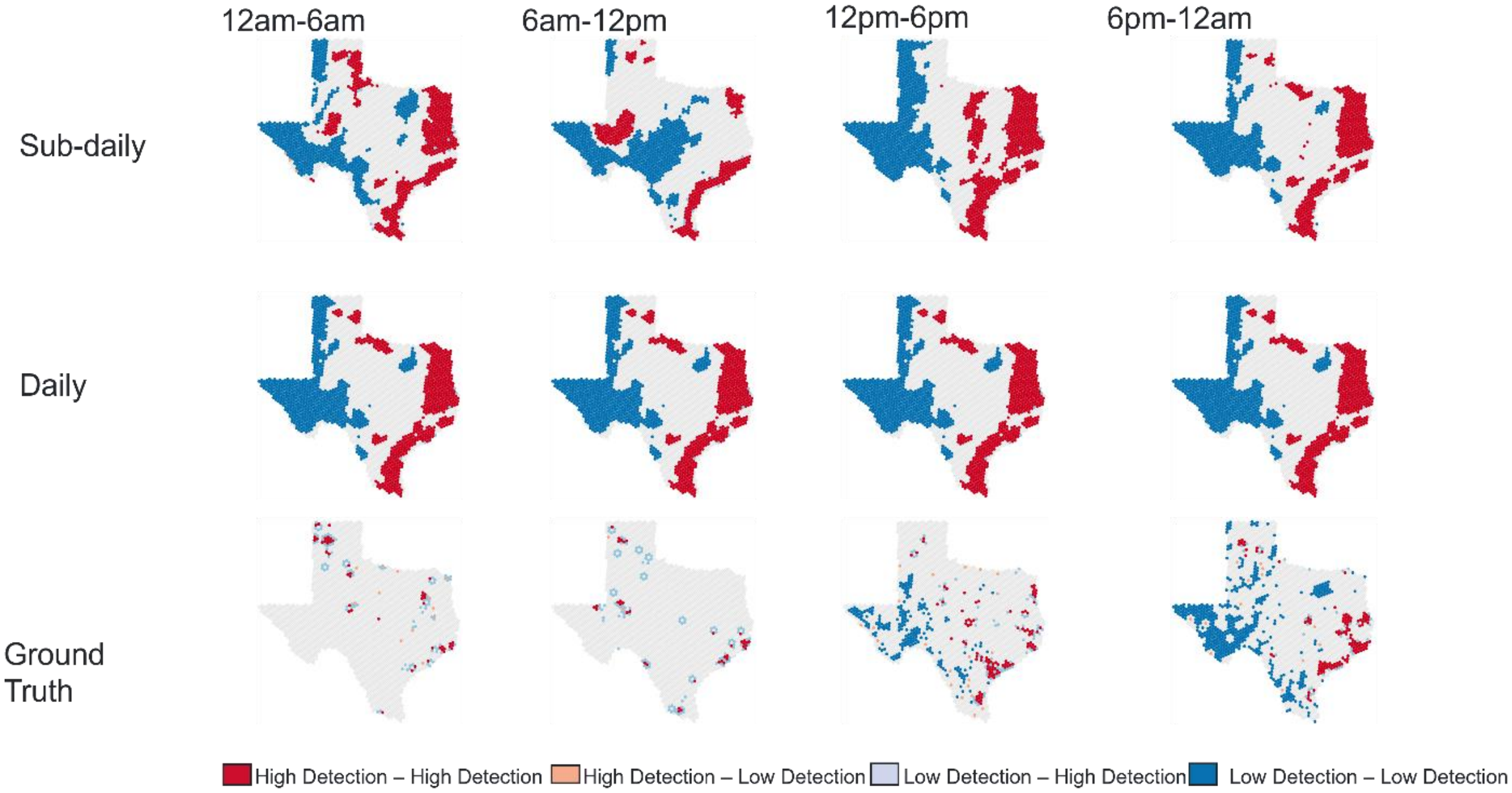

**Figure 2:** The LISA maps for Texas’ ignition detection results at the sub-daily level (top row) and daily level (middle row). The maps show how the sub-daily analysis captures the dynamic patterns of ignition locations, even if it is more conservative than the observed GOES pattern (bottom row).

Figure 2 shows how sub-daily model's cluster map is not static throughout the day. Moreover, the Moran's I shifts from 0.852 in the evening to 0.820 overnight, 0.919 in the morning and 0.891 in the afternoon, so the strength of clustering changes window to window, not just its location. Between the evening and overnight windows, 881 of 2,560 hexagons change cluster. Between overnight and morning a further 1,053 hexagons changes. This is the largest shift of the day, as eastern and central corridors join the hotspots. Between morning and afternoon there are 464 changes. Across all windows, 1,412 hexagons (55%) belong to a different cluster in at least one window. In the evening and overnight windows, the hot spots are the Panhandle, the central Hill Country and the Gulf Coast. In the morning and afternoon, they consolidate into a broad eastern belt. West Texas is a cold spot in every window, apart from small patches in the early windows.

The daily model, by contrast, produces an identical map in all four panels, so no hexagons change. It assigns one score per cell-day and broadcasts it to every window, so it cannot represent any movement of ignition patterns. Unlike the daily map, the observed GOES pattern does move. There are 1,053 hexagons changes that cluster across the four windows, and 827 still change when carry-over fires are removed. Observed clustering is also not constant through the day. Moran's I is 0.253 in the evening, drops to 0.091 overnight and 0.079 in the morning, and peaks at 0.355 in the afternoon.

The model and the observed GOES patterns both move across the day, but not in the same hexagons. A hexagon that changes cluster in the observed map is no more likely to change in the model's map than one that does not (odds ratio 0.81, 95% interval 0.57 to 1.17). This is expected from how the two maps are built. The model scores land by its features, so its map is smooth and shifts in broad regions (Moran's I above 0.82 in every window). The observed truth map is built from the fires that happened to fall in each hexagon, which are few in most places, so its classes shift partly by chance (Moran's I of 0.08 to 0.36). The fair question is not whether the two maps move in the same hexagons, but whether, in each window, the sub-daily map agrees with the observed one better than the daily map does. This can be seen in Section 5.2.

When examining the maps, it is important to realize that the historical record can only describe where ignitions have already been observed. It cannot assign elevated risk to a hexagon-window it has never seen a fire in. During the test period, 16.8% of first detections occurred in a hexagon-window with no recorded first detection in the training years. A method built purely on historical frequency gives these places no weight. A model trained on the drivers of ignition can still rank them, because it scores a place by its landscape and human access rather than by its fire history, and so carries risk over to similar places that have not yet burned. This is one reason the model ranks places better than climatology within the morning and afternoon windows.

This subsection completes the first research question. The sub-daily model ranks fires slightly better than the daily model on the matched sample. On the full population it catches more fires at every budget, in both the test period and the forward season. The window that carries that gain differs. For the test period, the overnight and afternoon windows had the best gain. Conversely, the evening window had the best gain in the forward season. Against climatology the model ties when one statewide budget is used, because the historical record spends its effort in the afternoon, when most fires occur. Within windows, the model ranks places better than the record in the morning and afternoon of the test period and in the evening of the forward season, and the two tie overnight in both. The test-period results hold when fires carried over from a nearby burning fire are removed. The sub-daily map also moves across the day, as the observed pattern does, though not in the same hexagons. The operational value of the sub-daily forecast is therefore twofold. It tells decision makers which places to watch in each part of the day, and combined with the historical record it gives the best statewide ranking tested.

## 5.2 Ignition Intensity and Spatial analysis

To address the second research question, the intensity model is examined. The rationale for a separate intensity model is that it can robustly examine how severe a fire would be if it the observed hexagon cell would ignite. This can complement the detection results as it can assist with prioritization. Moreover, a cell can be low risk by one measure and high risk by the other. The intensity model is trained to predict the log-transformed peak FRP a cell would reach if it were to ignite. This prediction is based on static features such as fuel, canopy, and terrain. Since the model is a regression rather than a classifier, it is evaluated on different metrics than the detection model (table 10). The baselines are a single static layer where the spearman correlation coefficient applies; therefore the $R^2$ and RMSE are omitted for the baselines only. The ignition intensity model is also compared against the hazard layers (FSim and Landfire) it is built from, to check that it adds insights beyond them.

**Table 10: Intensity model performance on held-out Texas fire cell-days (January 2025 to mid-September 2026**

| Ranking | Spearman $\rho$ | $R^2$ | RMSE (log FRP) | High-tercile recall |
| --- | --- | --- | --- | --- |
| Intensity model, Texas-only | 0.342 | 0.151 | 0.725 | 0.518 |
| Intensity model, tri-state (TX, NM, OK) | 0.338 | 0.145 | 0.728 | 0.511 |
| FSim burn probability alone | 0.158 | | | 0.427 |
| FSim burn probability + flame-length exceedance | 0.163 | | | 0.424 |
| LANDFIRE canopy fuel load alone | 0.092 | | | 0.402 |
| FSim flame-length exceedance alone | 0.090 | | | 0.396 |

The two training populations perform almost identically on the Texas test set. Texas-only is ahead by 0.004 in Spearman, with a 95% interval of [+0.001, +0.007]. Fuel and terrain, the drivers of intensity, carry similar information across the three states. The intensity model shows modest ranking skill, with a Spearman correlation of 0.34 between predicted and observed log-FRP and an $R^2$ of 0.151. Static landscape features explain about 15% of the variance in the log intensity of a new fire, as indicated by $R^2 = 0.151$. The model is also useful for picking out the hardest-burning fires. The high-tercile recall column is a recall metric calculated based on the third most intense test fires. The intensity models were able to capture about half (0.518 for Texas only, and 0.511 for tristate), while a random guess was only able to capture a third of these intense fires. This is consistent with the model's design, since it uses only slow-varying landscape features, with no wind or fuel-moisture forecast, and is not meant to explain most of the variance in fire behavior. The label also has a limit worth stating, it is the peak FRP from daytime VIIRS passes. Therefore, a fire that starts and is put out at night is measured only if it is still burning at the next daytime pass. Its purpose is to give a stable ranking of how hard the land would burn, and provide a fixed backdrop against which the moving detection scores can be read. It is still clearly better than the hazard layers it draws on. Its Spearman correlation is about double that of the best single layer, FSim burn probability (0.342 against 0.158), and the gap over the two FSim layers combined has a 95% interval of [+0.16, +0.20].

The value of the intensity model is that it ranks land along a different dimension from detection. Moreover, this type of framework follows a similar paradigm of Miller and Ager (2013), as they advocate for joining ignition likelihood and intensity (Miller & Ager, 2013). A model that only restated where fires are likely to start would add little when paired with a detection score. That is not the case here. The 2026 first detections fell disproportionately on land the intensity surface ranks low. The least intense tenth of the surface holds 13.3% of fires and the most intense tenth holds 5.9%. Across hexagons, the detection score and the intensity layer are negatively correlated in every window (Spearman −0.10 to −0.36). A combined framework can therefore separate a place that is both likely to ignite and likely to burn intensely from a place that is unlikely to ignite but would burn intensely if it did. To explore this, the two surfaces are paired through the BI-LISA analysis, as seen in figure 3.

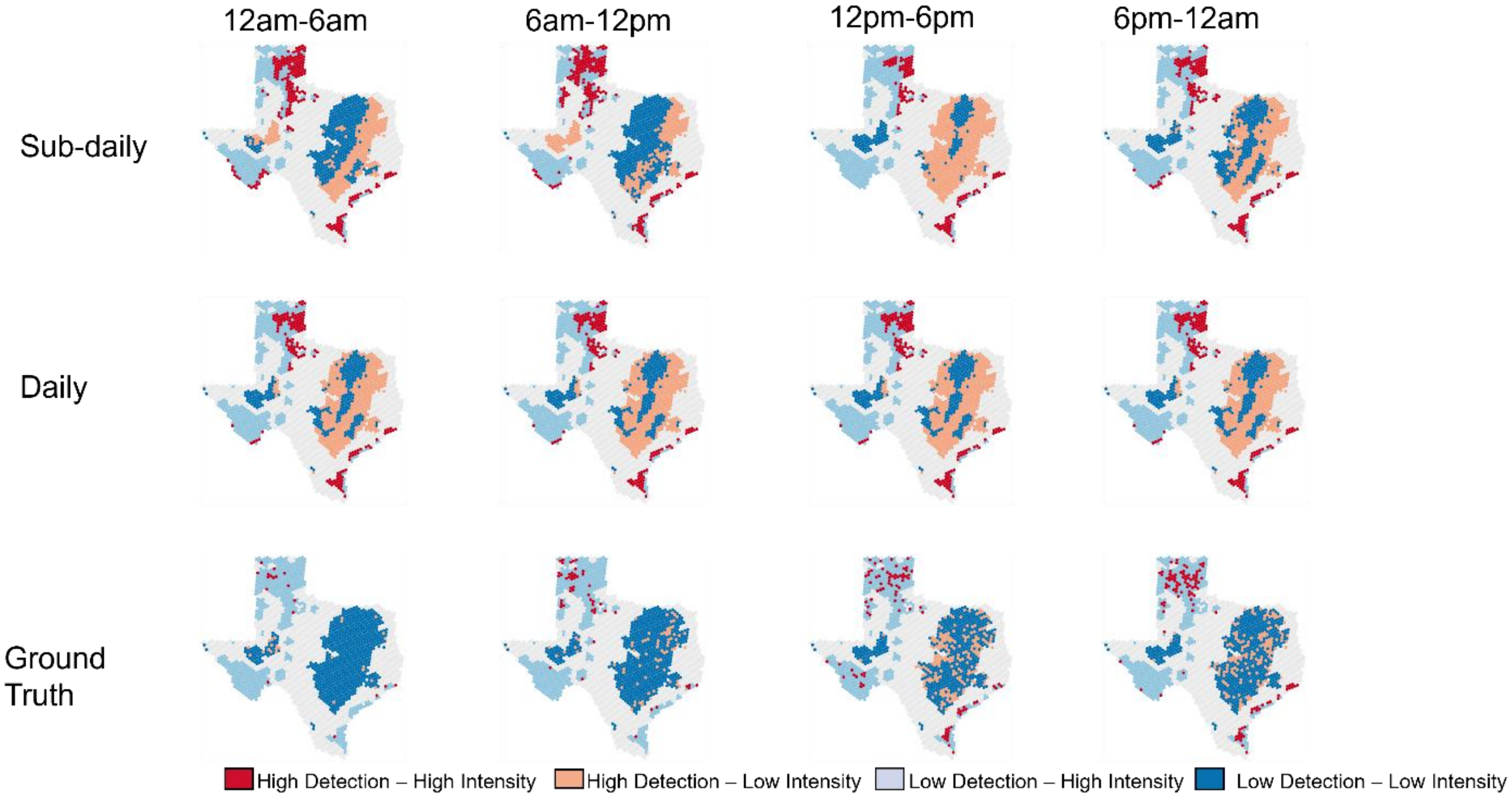

**Figure 3:** Bivariate LISA classes pairing each H5 hexagon's first-detection score with the static intensity of its neighbors, across Texas (January–July 2026), for the sub-daily model (top row), the daily model broadcast to every window (middle row), and observed GOES first detections paired with the same intensity layer (bottom row). Colored hexagons are the 1,255 whose neighboring intensity is significantly high or low ($p < 0.05$, 999 permutations). Their class is set by whether the detection score is above or below the window's statewide mean. Columns are the four windows, labeled in UTC and local time.

Figure 3 should be read as a cross-classification. The local bivariate test asks whether the intensity around a hexagon is unusually high or low, so the same 1,255 hexagons are classified in every map (550 surrounded by high intensity and 705 by low). Within that set, a hexagon is HH or HL when its detection score is above the statewide mean for the window, and LH or LL when it is below. A hexagon therefore changes class only when its detection score crosses that mean. Association between the two surfaces is tested by the global bivariate Moran's I, which is negative in every window ($-0.04$ to $-0.33$, permutation $p \leq 0.005$). At the scale of the whole map, high detection tends to sit beside low intensity.

The value of this mapping is that both ignition intensity and detection provide a holistic view on risk mapping, since both paradigms of innate risk and dynamic risk are captured together. This can lead to effective prioritization from decision makers. Since the intensity layer is static, this keeps roughly a majority of the HH and LL clusters in the same location. As seen, there are hot-spots through the Panhandle, Rolling Plains, central Gulf Coast, and Lower Rio Grande Valley. The cold-spots reside across the northeast and east areas of Texas.

Most of the movement comes from the HL cells. Of the 1,255 classified hexagons, 578 (46%) change class at least once across the day, against zero for the daily model and 515 (41%) for the observed GOES pattern itself. The single largest reorganization happens between 06Z and 12Z, when 508 hexagons change class, nearly double any other transition. At 12Z, HL jumps to 527, its high for the day, while LL falls to 178, its low; at 06Z the two are almost reversed, HL at 289 and LL at 416. The region breakdown shows this swing is concentrated almost entirely in East and Central Texas. The East/Central HL hexagons run from 222 at 06Z to 527 at 12Z, while West/Plains contributes at most 67 to that same class at any window. The observed fires show the same morning switch, with East/Central HL hexagons rising from 11 at 06Z to 206 at 12Z. The morning is also the window least affected by carry-over fires (7%), so the switch is not an artifact of fires spreading from the night before. The same rise recurs in the forward season. Statewide HL hexagons go from 436 overnight to 545 in the morning in the model map and from 16 to 113 in the observed map, against a fixed 508 in the daily map. This is where the prioritization value becomes concrete and time specific. A daily map assigns East and Central Texas a fixed HL count of 441 for the entire day. It cannot tell an operator that the region's ignition status is lowest around 06Z and sharply elevated by 12Z, when 305 additional East and Central Texas hexagons cross into the high-ignition class. A manager relying on the daily product either over-commits resources to the East all day or under-reacts specifically in the morning window when the real increase happens. The sub-daily map adds the time of day to that regional label.

One limitation of this analysis is that the morning East signal likely includes prescribed and agricultural burns. GOES records as first detections, so part of this class marks managed burning rather than unplanned ignition. There are no effective labels to filter out these prescribed burns, so including the whole GOES records was a necessary limitation.

The LH sleeper class provides the complementary, standing form of prioritization. Unlike HL, it does not cycle sharply through the day, holding between 333 and 425 hexagons across all four windows, concentrated in the northwest and west with a smaller patch in the Trans-Pecos and Big Bend area. The class is as stable in the forward season, at 405 to 436 hexagons. These are hexagons where ignition detection sits below the statewide mean in essentially every window, which makes them invisible to a detection-only watchlist, yet the land around them would burn intensely. This claim can be checked with real fires. Table 11 groups every held-out Texas new fire from January 2025 to mid-September 2026 by the class of its hexagon and compares how intensely it actually burned. These fires were not used to train the intensity model.

**Table 11: Observed intensity of held-out new fires by BI-LISA class of their hexagon**

| Class | New fire cell-days | Median peak FRP (MW) | Share in the most intense third |
| --- | --- | --- | --- |
| LH | 902 | 13.8 | 72% |
| HH | 1,560 | 11.1 | 65% |
| HL | 8,900 | 4.4 | 24% |
| LL | 2,531 | 3.9 | 19% |

Fires in sleeper hexagons are the most intense of any class. Their median peak FRP is 13.8 MW, against 4.4 MW in HL hexagons, and 72% of them fall in the most intense third of all fires, against 24% in HL. They burn as hard as fires in the HH hot spots. Sleeper hexagons are places where fires are rare but, when they happen, burn as hard as anywhere in Texas, so a low detection score there should not be read as safety. The HL class tells an operator when to act within the East, while the LH class informs decision makers which areas in the West would not be picked up by a detection model alone.

To further compare the two models against observed activity, table 12 scores each model's quadrant map against the observed quadrant map in every window. The intensity axis is shared, so any difference in agreement comes from the ignition detection axis. Raw agreement is not enough for this comparison, because some matches happen by chance and the amount depends on how common each class is. Therefore, Cohen's kappa is used to determine if the share of agreement is beyond chance. With four classes, chance agreement is well below 50%, so the score is computed from the real class frequencies and not from an even split. A higher kappa means the map's classification does more real work than simply landing on the most common class.

**Table 12: Agreement of each map's classes with the observed GOES map**

| Window (UTC, CST) | Sub-daily agreement | Sub-daily $\kappa$ | Daily agreement | Daily $\kappa$ | $\Delta\kappa$ | 95% interval, hexagons | 95% interval, spatial blocks |
| --- | --- | --- | --- | --- | --- | --- | --- |
| Evening (00Z, 18:00–24:00) | 0.594 | 0.438 | 0.551 | 0.398 | +0.040 | [+0.013, +0.066] | [−0.033, +0.112] |
| Overnight (06Z, 00:00–06:00) | 0.608 | 0.441 | 0.522 | 0.359 | +0.081 | [+0.052, +0.112] | [−0.017, +0.175] |
| Morning (12Z, 06:00–12:00) | 0.598 | 0.460 | 0.613 | 0.473 | −0.013 | [−0.038, +0.010] | [−0.042, +0.021] |
| Afternoon (18Z, 12:00–18:00) | 0.639 | 0.504 | 0.602 | 0.463 | +0.041 | [+0.022, +0.060] | [+0.015, +0.065] |

The sub-daily map agrees with the observed map at least as well as the daily map in every window. The differences are largest in the evening ($\Delta\kappa = +0.040$), overnight (+0.081) and afternoon (+0.041). Nearby hexagons are not independent, so the table also gives intervals that resample blocks of neighboring hexagons. On those intervals, only the afternoon gain is reliably above zero. In the morning the daily map is nominally ahead (−0.013), and the two cannot be told apart. In the forward season the afternoon gain is again reliable (+0.030, spatial-block interval [+0.013, +0.053]), as is the evening gain (+0.055 [+0.005, +0.103]). Mapped the same way, the climatology agrees with the observed map better than either model. This is expected, because both are maps of where fires were recorded, and fire locations in Texas recur from year to year. Map agreement is therefore not where the model adds value. Its value is in ranking places within a window (Section 5.1) and on land with no fire record.

These results address the second research question. Pairing intensity with detection shows that the two rank land differently, since fires start most often where the land would burn least intensely, and the BI-LISA map separates three situations that call for different actions. HH hexagons mark where likelihood and intensity coincide, the case for pre-positioning resources, especially in the afternoon. HL hexagons in East and Central Texas switch on between the overnight and morning windows, the case for timed morning patrols, a change the observed fires show as well and a daily map cannot. LH hexagons in the West stay low on detection in every window, yet the fires that start there burn as hard as anywhere, the case for a standing watch and fast verification of any reported start. These patterns are averages over January to July 2026, and individual dry or windy days may look different. To gain a better understanding of why these clusters occur, the following section examines the mechanisms behind the detection model's behavior.

## 5.3 Examining Ignition Mechanisms

The previous two sections showed where ignition detection and intensity cluster across Texas and where the two axes diverge. This section examines potential reasons for these patterns. The intensity axis is static by design, so it cannot be the source of any within-day movement or of the sleeper class's low detection score. Therefore, the mechanisms examined here focus on the detection axis. Specifically, what distinguishes the land in each bivariate class, what the detection model relies on, and what it loses when a feature group is removed.

First, the research compares LH against HH hexagons and LH against LL hexagons. The first comparison holds the surrounding intensity high and asks why detection is low in LH. The second holds detection low and asks why intensity is high. A Kruskal-Wallis test is used because the features are not normally distributed across hexagons and the classes are of unequal size. It tests whether a feature's distribution differs across the classes without assuming a distributional form. Cliff's delta is reported alongside it because, with 1,255 hexagons, almost any difference is statistically significant, and the size of the difference is what matters. Table 13 reports the median effect across the four windows for each candidate feature. The features cover four candidate explanations for a sleeper hexagon: (1) fuel and terrain, which set intensity and distinguish natural from human ignition regimes; (2) access and population, which carry the human-ignition signal the detection model relies on; (3) fire history, which is what the model learns from and what a climatological product would use; and (4) lightning and diurnal weather, which would carry a natural-ignition signal the model does not represent. Lightning is included here as a diagnostic rather than a model input, and the rationale is given at the end of this section. Each feature is the mean over the H3L8 hexagon. Because the classes are defined partly by the model's own score, features the model uses are expected to differ between classes, so table 13 marks which features are model inputs. The rows that are not inputs are the more independent evidence.

**Table 13: Features that distinguish sleeper (LH) hexagons with Kruskal-Wallis and median Cliff's δ across the four windows**

| Feature | Group | Model input | δ (LH vs HH) | δ (LH vs LL) | Windows significant | Worst-case p-value |
| --- | --- | --- | --- | --- | --- | --- |
| Elevation | Fuel/terrain | Yes | +0.705 | +0.896 | 4/4 | $3.2×10^{-109}$ |
| Training-period fire rate | Fire history | No | −0.620 | −0.552 | 4/4 | $3.6×10^{-50}$ |
| Distance to power line | Access | Yes | +0.420 | +0.733 | 4/4 | $1.3×10^{-94}$ |
| Lightning-day share (2026) | Lightning | No | +0.388 | −0.226 | 4/4 | $1.4×10^{-30}$ |
| Wind-gust amplitude (diurnal) | Weather | Partly | +0.328 | +0.025 | 4/4 | $1.8×10^{-11}$ |
| Afternoon VPD | Weather | Partly | +0.291 | +0.804 | 4/4 | $1.2×10^{-90}$ |
| Canopy base height | Fuel/terrain | Yes | −0.283 | −0.902 | 4/4 | $3.1×10^{-141}$ |
| Slope | Fuel/terrain | Yes | +0.241 | +0.007 | 3/4 | 0.033 |
| Burn probability | Fuel/terrain | Yes | −0.236 | +0.673 | 4/4 | $9.6×10^{-110}$ |

| Feature | Group | Model input | $\delta$ (LH vs HH) | $\delta$ (LH vs LL) | Windows significant | Worst-case p-value |
| --- | --- | --- | --- | --- | --- | --- |
| Overnight-minus-day gust | Weather | Partly | +0.228 | +0.035 | 4/4 | $4.0 \times 10^{-4}$ |
| Canopy fuel load | Fuel/terrain | No | −0.223 | +0.617 | 4/4 | $6.3 \times 10^{-86}$ |
| Population density (mean) | Access | No | −0.219 | −0.877 | 4/4 | $7.8 \times 10^{-135}$ |
| Road distance | Access | Yes | +0.147 | +0.615 | 4/4 | $7.3 \times 10^{-69}$ |
| Fires-on-lightning-day share | Lightning | No | +0.115 | +0.186 | 4/4 | $6.7 \times 10^{-8}$ |

When observing the table, three groups of features separate the LH clusters. The first is terrain and fuel. Sleeper hexagons sit at much higher elevation than both HH and LL ($\delta = +0.71$ and $+0.90$), with a canopy base height near zero ($\delta = -0.28$ and $-0.90$), which means grass and shrub fuel with no tree canopy rather than forest. Compared with the LL cold spots, they also have higher burn probability ($\delta = +0.67$) and drier afternoon air ($\delta = +0.80$), the profile of arid open rangeland. The second is access. Sleeper hexagons are far from power lines and primary and secondary roads ($\delta = +0.42$ and $+0.15$ against HH; $+0.73$ and $+0.61$ against LL) and almost unpopulated ($\delta = -0.88$ against LL). Population density is not a model input. It was tested during development and left out, because it raised recall at a 10% budget only from 46.3% to 46.9% and left recall in the HL class unchanged (32.9% to 32.8%). Therefore, this is not simply the model’s own logic coming back. The human-activity signal that the detection model draws from road and power-line distance is absent there. The third is fire history. Sleepers have the lowest training-period fire rate of any class ($\delta = -0.62$ and $-0.55$), so neither the model nor a frequency-based product has a record to learn from. The lightning indicators are mixed. The lightning-day share is higher than in HH ($\delta = +0.39$) but lower than in LL ($\delta = -0.23$), so the hexagon climatology alone does not settle whether lightning matters for sleepers. Taken together, the sleeper hexagons are remote, high, grass-fueled land with little human presence and little recorded fire. That profile is consistent with a natural-ignition regime rather than a human one, although the lightning evidence alone does not establish it. The profile matches that of lightning fires in the western United States, which start at higher elevation and lower human modification(Pourmohamad et al., 2025). In Texas agency records, however, lightning fires are densest in the eastern forests(Zhang et al., 2025).

To complement the cluster comparison, the research examines what the detection model itself relies on. SHAP values give each feature's contribution to a single prediction, in log-odds, and the mean absolute value over many rows gives its overall weight. Table 14 reports this for the final Texas-only model, averaged over the three seeds on the Texas test rows. Elevation ranks first (0.62), followed by forecast VPD (0.45), ecoregion (0.39) and forecast temperature (0.33). Grouped by feature type, terrain and access carry 37% of the total attribution and forecast weather 27%, with fuel and calendar near 10% each and hour of day at 6%.

**Table 14: Feature attribution of the sub-daily detection model (mean |SHAP|, log-odds)**

| Group | Features | Group total | Share | Top feature in group |
| --- | --- | --- | --- | --- |
| Terrain and access | elevation, ecoregion, slope, aspect, distance to road, distance to power line | 1.58 | 37% | Elevation (0.62) |
| Forecast weather | VPD, temperature, soil moisture, wind gust | 1.16 | 27% | VPD (0.45) |
| Fuel | burn probability, flame-length exceedance, canopy base height, canopy bulk density | 0.45 | 10% | Flame-length exceedance (0.21) |
| Calendar | month, day of week, weekend, holiday | 0.43 | 10% | Month, cosine (0.19) |
| Hour of day | hour, sine and cosine | 0.24 | 6% | Hour, sine (0.16) |
| Drought | drought index | 0.23 | 5% | Drought index (0.23) |
| Interactions | burn probability × VPD, burn probability × drought | 0.23 | 5% | Burn probability × VPD (0.15) |

SHAP also gives the direct reason the model scores sleeper land low, which Table 13 cannot. SHAP contributions add up to the model's score, so the gap between cells in LH hexagons and cells in HH hexagons can be split into the part each feature group contributes. Cells in LH hexagons score 3.16 log-odds below cells in HH hexagons, and terrain and access account for 75% of that gap. Most of it comes from elevation (−1.31) and ecoregion (−0.69), with power-line distance a distant third (−0.23). The model scores sleeper land low mainly because it is high western land. In Texas, elevation and ecoregion stand in for where people live and where fires have been recorded, so the model has learned those patterns through the landscape. The same logic explains the HL class in the East. Hexagons that stay HL all day are populated, accessible land, with about three times the population density of hexagons that stay LL. The model scores them high for the reason it scores sleepers low: human access. What changes between the overnight and morning windows is the order of places. The model has learned, from where first detections occur in each window, that eastern land rises relative to the rest of the state in the morning. This comes from the time and place features together, not from the forecast weather, which can be removed from the morning window without loss (table 15). Part of this learned morning pattern is likely the daily rhythm of prescribed and agricultural burning in the East.

To further examine the model, a feature ablation was conducted. Each feature group is removed and the model is retrained with the same recipe and seeds, and the change in AUC-PR on the matched test sample is recorded (table 15). SHAP measures what the model uses when a feature is present; ablation measures what the model loses when it is absent.

**Table 15: Feature-group ablation of the detection model**

| Group removed | All windows | 95% interval | 00Z | 06Z | 12Z | 18Z |
| --- | --- | --- | --- | --- | --- | --- |
| Terrain and human access | −0.133 | [−0.160, −0.107] | −0.031 | −0.179 | −0.103 | −0.157 |
| Calendar | −0.014 | [−0.024, −0.005] | −0.003 | +0.008 | −0.022 | −0.012 |
| Fuel | −0.011 | [−0.015, −0.006] | +0.002 | −0.003 | −0.012 | −0.012 |
| Hour of day | −0.009 | [−0.013, −0.006] | −0.012 | −0.090 | −0.003 | −0.007 |
| Forecast weather (four fields) | −0.000 | [−0.015, +0.013] | −0.003 | +0.027 | +0.013 | −0.006 |
| Drought index | +0.004 | [+0.001, +0.007] | +0.003 | −0.004 | +0.004 | +0.004 |

Removing the terrain and human-access group costs 0.133 AUC-PR overall and 0.179 overnight, an order of magnitude more than any other group. Removing forecast weather costs nothing, and its interval is centered on zero. That result drops only the four forecast fields. Removing them together with burn probability × VPD changes AUC-PR by −0.005 (95% interval [−0.021, +0.011]), and removing both interaction terms changes it by +0.001 ([−0.001, +0.002]). Calendar costs 0.014 and fuel 0.011. The results from tables 14 and 15 disagree on weather, and the disagreement is informative. Weather carries 27% of the attribution because the model routes predictions through it, but the static and calendar features that remain recover the same ranking, so its information is substitutable. This follows from the design as every fire is compared only with places on the same date and in the same window. This means the model learned to rank places, not to tell dangerous days from quiet ones. One row is window-specific in a way the others are not. The hour-of-day encoding is almost free to remove overall but costs 0.090 AUC-PR overnight (95% interval −0.139 to −0.051), the second-largest overnight effect after terrain and access. The overnight window is where the model treats the day as most different, and it does so through a learned time-of-day pattern rather than the night's forecast weather. This effect holds when fires carried over from a nearby burning fire are removed, though it rests on only 236 overnight test fires.

The sleeper profile raises an obvious question. If fires on this remote, unpopulated land are not started by people, the likely alternative is lightning. Lightning is not one of the model's inputs. It was tested as an input during development and left out for two reasons. First, adding it did not enhance the model’s performance. A daily lightning flag lowered recall on lightning-day fires (from 23% to 12% at a 10% budget), and a forecast flash rate matched to each window left it unchanged. Second, the forecast lightning describes the wrong thing for this purpose. A forecast-lightning day is usually a stormy, wet day, when fewer fires start. Additionally, the forecast lightning at a fire's cell often arrives after the fire rather than before it. A model given this field learns that lightning days are quiet, which is the opposite of what a strike-started fire needs. Lightning is therefore used here as a diagnostic, to ask whether the fires the model misses are the ones that fall on lightning days. A hexagon-day counts as a lightning day when the HRRR forecast flash rate is above zero. Fires on forecast-lightning days are only 3.1% of all fires, but they concentrate in the evening (10.4% of evening fires) and in the sleeper class (11.1%, against about 2% in the other classes), and the model catches about half as many of them (23% against 47% at a 10% budget). The fires the model misses most therefore lean toward stormy days and sleeper land. Because a forecast-lightning day marks a stormy day rather than an observed strike, this links the model's misses to convective days but cannot show that lightning caused those fires. Leaving lightning out is consistent with its small share of Texas fires, 4.74% in agency records (Zhang et al., 2025).The western United States ignition model of Pourmohamad et al. (2026) also has no strike input and captures only the conditions receptive to a lightning fire (Pourmohamad et al., 2026). Zhang et al. (2025) used observed strike density, which is not available a day ahead (Zhang et al., 2025). Representing lightning properly would need observed strikes with a time lag, such as data from the Geostationary Lightning Mapper, which is left for future work.

Together, these analyses answer the third research question in three parts. Where fires start is set, in this model, by landscape and human access: access makes the populated East visible and leaves the remote West invisible. When they start within the day is carried by a learned time-of-day pattern, strongest overnight, while the forecast weather adds nothing to locating fires within a window. What the model cannot see is land with no human footprint and no fire record, the high, remote, grass-fueled country of the sleeper class, where Section 5.2 showed the fires that do start burn as hard as anywhere. The bivariate maps located the blind spot; this section explains what it is made of and why the model cannot see it.

# Discussion

The main contribution of this study is that resolving a day-ahead ignition forecast into six-hour windows adds operational value. It shows when risk concentrates as well as where, and pairing it with intensity turns that timing into different actions for different land. Pre-ignition wildfire forecasting exists to support decisions made before signs of a fire are discovered, such as smoke. Preparedness efforts include where to stage initial-attack crews, when to run reconnaissance patrols and how closely to watch dispatch across a shift. The detection model in this study ranks cells and windows by the likelihood that the first detection of a fire lands there. Whether that detection becomes a wildfire would depend on fuel, wind and response. The purpose of the model is to forecast where attention should sit in the next 24 to 48 hours. This model would synergize with spread propagation models such as (Esparza, Ayanzadeh, et al., 2026; Han et al., 2026; Kanmani et al., 2026) or even where to implement graph models at the neighborhood model (Chulahwat et al., 2022; Esparza, Battala, et al., 2026). It acts as the first indicator of wildfire risk and is issued a day ahead at the sub-daily level, so its insights match the shifts that agencies plan around.

Across 11,785 out-of-sample first detections in Texas from January to July 2026, scored on every hexagon at the true base rate of 0.0017% per cell-window, the six-hour model catches more fires than an identically specified daily model at every land budget (46.3% against 41.2% when 10% of cell-windows are flagged), and it does so again in a later season it had never seen. Within each window it also ranks places better than the historical record of where fires have started, in the morning and afternoon at every budget and in the evening at tight budgets. Combining the model with that record, with the weight chosen on an earlier year, catches 52% of fires at the same 10% budget, more than either alone. The pooled gain over the daily model is modest, about five points of recall, or roughly 600 more first detections over the seven months for the same effort. In the forward season the blend again leads (43.9% against 41.3% for the record alone), while the window that carries the gain over the daily forecast moves from the overnight and afternoon to the evening. The larger difference, though, is that the forecast moves. A daily forecast fixes priorities for all 24 hours. The sub-daily surface places the afternoon peak, the morning rise in the East and the quiet of the overnight hours at their hours, and more than half of Texas changes cluster class at least once across the day. A daily map averages these into one picture that is right on aggregate and wrong at any given time.

The mechanism analysis explains why the forecast behaves this way, and it suggests that ignition and fire behavior in Texas follow two different clocks. Where a new detection appears within a window is set by landscape and human access. Removing terrain and access costs the model 0.133 AUC-PR, an order of magnitude more than any other feature group, and it scores remote western land low mainly through elevation and ecoregion. In Texas those features stand in for where people live and where fires have been recorded. When within the day risk concentrates is carried by a learned prior on the hour, which matters most overnight and survives removing fires carried over from the evening. Forecast weather adds nothing to this ranking. That is not because the land reproduces the weather, in fact, the land features explain only 3% to 28% of the weather’s variation within a window. The minimal impact of forecasting features is because the weather pattern within a window carries no information about where first detections occur once the land is known. Pourmohamad et al. (2025) report the same pattern when classifying ignition causes (Pourmohamad et al., 2025). Weather contributed little there because every fire in their sample had already started under ignition-conducive conditions. Pourmohamad et al. (2026) likewise conclude that weather alone does not predict ignitions, and that ignition probability stays high where human factors dominate (Pourmohamad et al., 2026). Every fire was compared only with places on the same date and in the same window, so the model learned to rank places, not to tell dangerous days from quiet ones, and it learned a time-of-day pattern. Forecast weather was included because an operational product would have it. The ablation shows the within-window ranking does not depend on it, so the sub-daily map is not sensitive to forecast error. Weather still decides which days are dangerous, which this design removes and does not test. Fire behavior is different. Once a fire is burning, its intensity follows fuel, terrain and the weather of the hour (Al, 2025; Tong & Gernay, 2023b). The intensity surface here captures only the fuel and terrain part, by design, which is why it can serve as a fixed backdrop for the moving detection score. In a human-dominated landscape like Texas, where a fire starts follows where people are and the time of day, while how hard it burns follows the land and the atmosphere.

Pairing the moving detection score with the fixed intensity surface separates three operational postures that a single daily map merges. Miller and Ager (2013) note that a place with low likelihood and high consequence can carry the same estimated risk as one with high likelihood and low consequence, and that telling such cases apart is a basic challenge (Miller & Ager, 2013). A single combined index would merge the HL and LH classes for that reason, so the two scores are cross-classified here and not multiplied.

1. **Pre-positioning where likelihood and intensity coincide (HH).** Across the Panhandle, the Rolling Plains, the central Gulf Coast and the Lower Rio Grande Valley, a high detection score sits beside open fuel that would burn intensely. This is the clearest case for staging suppression resources, especially in the afternoon window, which carries 58% of first detections.

2. **Shift-timed patrol where fires are frequent and milder (HL).** In East and Central Texas, HL hexagons rise from 222 overnight to 527 in the morning, and the observed fire pattern shows the same switch (11 to 206 hexagons). A daily map fixes East and Central Texas at 441 HL hexagons all day. It either over-commits overnight watch or under-staffs the morning, when the increase actually happens. Part of this morning signal is likely prescribed and agricultural burning, which GOES records as first detections, and satellite fire products cannot separate prescribed burns from other fires. That makes the morning window the time to separate authorized burns from escapes, through patrols, spotter routes and screening of alerts, before afternoon winds build.

3. **Standing watch where fires are rare but intense (LH, the sleeper class).** Across 333 to 425 hexagons of high, unpopulated grass and shrub land in Northwest and West Texas, the Trans-Pecos and Big Bend, the detection score stays below the statewide mean in every window. These hexagons are invisible to a detection-only watchlist. Yet the fires that do start there burn as hard as those in the hot spots: their median peak FRP is 13.8 MW, against 4.4 MW in the HL class. A low score there should not be read as safety. Routine patrol staging is inefficient, but any report of a start, from a lightning sensor, an aircraft or the field, deserves prompt verification. Studies of initial attack find that early detection and ground access shape whether a fire is contained, which is what this land lacks.

The detection model is anchored to human access, so in populated corridors people already report fires quickly. Satellite feeds mainly serve to confirm and locate ignitions. In the sleeper class the same absence of people that lowers the forecast also delays discovery. That makes the LH map a candidate guide for where fixed detection cameras or more sensitive review of satellite hotspots would add the most. This practical implementation can be tested in future research. The window-resolved surface is also a prior for downstream models. A spread model needs a starting point, and a satellite detection model scanning the whole state treats every pixel as equally likely. Conditioning either on the ignition forecast narrows the search to the land where the next first detection is likely, information those models cannot derive from their own inputs. The mechanisms say how that prior should be weighted. The prior is strong in populated areas and in the afternoon. In the sleeper class and overnight it is a floor rather than a forecast, and other sources, such as observed lightning and active-fire tracking, could provide more useful insights.

The computational contribution is the framework itself. A forecast-driven, window-resolved ignition model paired with an intensity surface, benchmarked against both a daily model and the historical record, mapped with a bivariate spatial statistic. Then, the models’ outputs are dissected with SHAP and ablation, which assess the forecasting behavior. By combining each step, they turn a risk map into an instrument that can be interpreted by decision makers.

In practice, the framework would fit into the early routine of agencies such as Texas A&M Forest Service and the Texas Division of Emergency Management, as this framework can enhance their existing tools. Every dynamic input comes from the previous morning’s 12Z HRRR run and the weekly Drought Monitor release, so the four window surfaces and the paired bivariate maps can be produced automatically each morning as a shift-level companion to the daily fire-danger outlook. Each class then points to a different action. HH corridors guide where robust monitoring can take place. HL transitions in the East guide when morning patrols and burn-ban messaging goes out. LH hexagons in the West raise the priority of verifying any reported start in a district the forecast otherwise ranks low. In this sense the framework is a spatial decision-support product. It turns satellite, landscape and forecast data into a map that tells an agency where, and in which shift, to act.

The surface should be used as a watchlist rather than a trigger. At a true base rate of 0.0017%, any single cell-window is unlikely to ignite, so precision is inherently low and the forecast cannot dispatch crews on its own. What it can do is tell an agency where to look first for the effort it can afford. Flagging 1% to 10% of cell-windows covers 18% to 46% of first detections with the model alone, and 23% to 52% when it is combined with the historical record. Before relying on it, an agency could run one shadow season, logging each morning's watchlist against dispatch records, verification times and observed fire intensity. That would show, for the same staffing, how many starts a paired detection-and-intensity watchlist catches and how many intense fires it reaches early.

This research is not without limitations. The test covers one January to July period and one later season in a single state, and the window that carries the sub-daily gain differed between the two. The framework also covers likelihood and intensity, two of the three components of risk in Miller and Ager (2013), and leaves effects on the values at risk outside its scope (Miller & Ager, 2013). For example, the model ranks places within a window rather than telling dangerous days from quiet ones. Therefore, a temporal model of how many fires to expect in each window, driven by weather anomalies, is the natural companion to it. The label is satellite detection rather than an ignition report database like the FPA-FOD data. The rationale is that the research required hourly data for the sub-daily component, and the FPA-FOD data ends at 2020. These satellite detection fires miss small grass fires, includes prescribed and agricultural burns, and holds few fires at night. The label also counts some fires more than once. About 16% of test first detections followed a GOES detection within about 3 km in the previous 24 hours, and the model was trained on this uncorrected label. To mitigate these limitations, future research could train a model that includes a de-duplicated label, linking satellite detections to burn permits and incident reports, and adding more years of night fires. The bivariate maps are a cross-classification over seven months at one hexagon size, so testing other resolutions and single outbreak days would show how stable the classes are. The maps are also a classification and not a local test of association, because significance in the local bivariate statistic depends on the neighboring intensity alone. Finally, the model cannot see lightning, and the obvious fixes did not help, so observed strikes with a time lag are the untested next option. Its reliance on elevation and ecoregion as stand-ins for where people live also means its logic may not carry over to states where remote land is not where fires are rare, which extending the framework to New Mexico and the western United States would test.

The central finding of this study is that ignition risk is not a single daily map. Where fires start in Texas changes across the day: the East switches on in the morning, the afternoon carries most of the risk, and the remote West stays quiet in every window while its land waits to burn hard. A daily forecast flattens these into one picture that is right on average and wrong at any given hour. A sub-daily forecast restores them. It ranks places better than the historical record within the morning and afternoon windows of the test period, and it ranks them best when the two are combined. Paired with intensity, it separates the places to staff, the hours to patrol and the land to watch. Because its reasons are exposed, from the landscape and access it learned to the blind spot it cannot see, it can be trusted where it is strong and supplemented where it is not. The value of a day-ahead ignition forecast is not that it predicts every fire. It is that it tells decision makers where and when to look, and where they should not assume they are safe.

## Conclusion

Using 11,785 out-of-sample GOES first detections from January to July 2026, this study compared a day-ahead six-hour detection model with an identical daily model and with the historical record of where fires have started, holding the label, predictors and training design constant. The six-hour model caught more fires than the daily model at every land budget (46.3% against 41.2% when 10% of cell-windows are flagged), and within the morning and afternoon windows it ranked places better than the historical record. Combined with that record, it caught 52% of fires at the same budget, the best of any ranking tested. Both results held in a later season scored after the models were frozen. Its map also moves: 55% of the hexagons change cluster class across the four windows, while a daily map stays fixed. Paired with a static intensity surface, the forecast separates three situations a single map merges: HH corridors where fires are likely and would burn hard, HL land in East and Central Texas that switches on between the overnight and morning windows, and LH sleeper land in West Texas that is rarely flagged yet where the fires that do start burn as hard as anywhere (median peak FRP 13.8 MW, against 4.4 MW in HL).

The mechanism analysis explains these patterns. The model's skill rests on terrain and human access (a loss of 0.133 AUC-PR when removed) and, overnight, on a learned time-of-day pattern (a loss of 0.090), while forecast weather can be removed without loss. This is why the forecast is strong along populated corridors and blind to remote, high, unpopulated grassland. Used as a watchlist rather than a trigger, the framework gives decision makers a transparent, day-ahead guide: where to pre-position in the afternoon, when to patrol in the East, and where in the West a reported start deserves fast verification. Coupling it with observed lightning strikes and ground incident records, and with a model of which days are most dangerous, would extend it from the human patterns it has learned toward the full range of wildfire ignitions.

## Declaration of generative AI use

During the preparation of this work, the authors used Claude for language editing, code optimization, and readability improvement. After using these tools, the authors reviewed and edited the content thoroughly to ensure the ideas conveyed and results are genuine. The authors take full responsibility for the content of the article.

## Data availability

The data used in this study can be made upon request

## Funding statement

This research did not receive any funding

## Acknowledgements

The authors would like to thank fellow Urban Resilience.AI laboratory members, Keshvi Shah and Andres Sabye Rivera for their early support on this.